%% file: main.tex
\documentclass{article}

\usepackage[preprint]{neurips_2026}

\usepackage[utf8]{inputenc}
\usepackage[T1]{fontenc}
\usepackage{amsmath,amssymb}
\usepackage{graphicx}
\usepackage{booktabs}
\usepackage{tabularx}
\usepackage{multirow}
\usepackage{hyperref}
\usepackage{url}
\usepackage{nicefrac}
\usepackage{microtype}
\usepackage{xcolor}
\usepackage{xspace}
\usepackage{subcaption}
\usepackage{tikz}
\usepackage{placeins}
\usepackage{listings}
\newcommand{\codebefore}{\par\smallskip\noindent\minipage{\linewidth}}
\newcommand{\codeafter}{\endminipage\par\smallskip}
\lstnewenvironment{code}{\codebefore}{\codeafter}
\usetikzlibrary{arrows.meta,positioning,calc}

\newcommand{\bench}{\textsc{CreditBench}\xspace}   %
\newcommand{\Vk}{V_k}
\newcommand{\Ak}{A_k}

\title{Counterfactual Ground Truth for Credit Assignment\\in Agent Trajectories}

\author{%
  Michael Glass \quad Shankar Subramanian \quad Gaetano Rossiello\\
  \textbf{Kavitha Srinivas \quad Michael Katz}\\[2pt]
  IBM Research AI\\[2pt]
  \texttt{\{mrglass,dharmash\}@us.ibm.com}\\
  \texttt{\{gaetano.rossiello,kavitha.srinivas,michael.katz1\}@ibm.com}
}

\begin{document}

\maketitle

\begin{abstract}
\input{sections/abstract}
\end{abstract}

\input{sections/introduction}
\input{sections/related}
\input{sections/ground_truth}
\input{sections/benchmark}
\input{sections/metrics}
\input{sections/baselines}
\input{sections/results}
\input{sections/conclusion}

\bibliographystyle{plainnat}
\bibliography{references}

\appendix
\makeatletter
\let\cb@table\table \let\cb@figure\figure
\renewcommand{\table}[1][]{\cb@table[!htbp]}
\renewcommand{\figure}[1][]{\cb@figure[!htbp]}
\makeatother
\newcommand{\appsection}{\FloatBarrier}
\appsection\input{sections/appendix_tool}
\appsection\input{sections/appendix_replay}
\appsection\input{sections/appendix_rankmetrics}

\appsection\input{sections/appendix_baselines}
\appsection\input{sections/appendix_results}

\appsection\input{sections/blind}

\appsection\input{sections/cost}
\appsection\input{sections/analysis}
\appsection\input{sections/appendix_datasets}

\end{document}

%% file: sections/abstract.tex
How can we tell whether a method that assigns credit to the individual steps of an agent trajectory is assigning it correctly? 
Credit assignment is central to reinforcement learning for LLM agents, yet the credit signals in use, from LLM judges to outcome-conditioned likelihood ratios, are validated only indirectly through downstream task success. 
We construct counterfactual ground truth for real tool-using agents: a recorded trajectory is replayed at the boundary between the agent harness and the language model, branched after a chosen step, and continued live by the same policy, so the empirical success rate of the continuations estimates the value of the state after that step and the difference between consecutive steps estimates the advantage of the action taken. 
We release \bench to provide a component-level evaluation of credit assignment methods over agent trajectories.
It comprises 980 trajectories over three benchmarks of data analysis, data-lake question answering and spreadsheet manipulation, with value, advantage and cost labels on 2,589 steps and confidence intervals. 
We evaluate twelve credit assigners, including nine LLM judges, 
and compare the resulting method ranking with the ranking induced by the human step-correctness labels of AgentProcessBench. 
Given the outcome, the best judges recover the sign of a decisive step's advantage on 77--79\% of the steps they commit to and locate the step that decided the run in 39\% of trajectories, but no judge recovers the size of an advantage, and without the outcome sign accuracy falls to chance for most judges.
Human correctness labels rank the judges like our attribution metrics (Kendall 0.6) and unlike our sign-accuracy metric (0.06).  
Human labels are a fair proxy for choosing a culprit finder and a poor one for choosing a training signal.

%% file: sections/introduction.tex
\section{Introduction}
\label{sec:intro}

An LLM agent solving a data-analysis task takes thirty tool calls and
fails. Which of them is to blame? Reinforcement learning answers with a
single number: the trajectory's return, assigned to every step alike by
GRPO and its relatives~\citep{shao2024deepseekmath}, so that the one
wrong filter in step twelve and the twenty-nine correct steps around it
are pushed in the same direction by the same amount. On long-horizon tasks this is the central obstacle, the credit
assignment problem in its original
form~\citep{minsky1961steps,sutton1984temporal,pignatelli2024survey}:
the gradient from a trajectory of length $T$ carries one bit of
information about $T$ decisions, most of which were
fine~\citep{greensmith2004variance,arjona2019rudder,ni2023transformers}.
A survey counts 47 methods proposed in two years to sharpen it, by
rolling out alternatives at a step, by training a process reward model,
or, most cheaply, by asking a language model which steps
mattered~\citep{casurvey2026}.

The judge is the tempting option. It needs no rollouts, no simulator and
no training; one prompt turns any trajectory into a per-step score, and
methods built on it report downstream gains on $\tau$-bench, web agents
and tool-use benchmarks~\citep{tarl2025,webshepherd2025,draco2026}. 
But the indirect metric of improved training performance makes comparison of different credit assignment approaches slow and difficult.
The one direct test of judge credit against executed
counterfactuals, on a text game with small policies, found it no better
than a shuffle of its own values~\citep{zhang2026credit}; the one
benchmark of judges against human step labels found the best of them
right about the culprit step 14\% of the time~\citep{zhang2025whowhen}.
Neither says what a frontier judge knows about a frontier agent on real
tool-using tasks, and neither measures credit against what credit is
supposed to be: the causal effect of the step on the outcome.

Causal effect is straightforward to measure.
Branch the run after step $k$, let the
same policy continue many times, and the success rate of the
continuations is the value of the state the step produced; the
difference between consecutive values is the advantage of the action,
measured against the alternatives the policy itself would have taken.
Beyond computational expense, the obstacle has been
reconstructing the state after step $k$: prior work restores a
simulator or a container snapshot, which requires owning the
environment. We observe that the one interface every agent harness
passes through is the chat-completions call, and that freezing the
model's recorded replies up to step $k$ and re-running the whole system
against them rebuilds the state without touching the harness, the
tools or the container.

Our contributions are:
\begin{itemize}
\item \textbf{A ground-truth method} that needs only the chat-completions
  boundary: a recorded run is replayed against its own model outputs up to
  a chosen step and continued live by the same policy, giving the value of
  every prefix and the advantage of every action, with confidence
  intervals (Section~\ref{sec:ground_truth}). A released tool,
  \texttt{cb}, applies it to any Harbor-compatible~\citep{harbor2026} dataset
  (Appendix~\ref{app:tool}).
\item \textbf{The \bench dataset}: 980 trajectories, 364 of them labelled at
  every step, with value, advantage and cost labels on 2,589 steps, and a
  selection rule that concentrates the labelling budget where credit is
  measurable (Section~\ref{sec:benchmark}).
\item \textbf{Metrics with a measured ceiling}: we show that rank
  correlation, the metric of prior audits, cannot separate credit
  assigners against sampled ground truth, and score instead the sign of
  decisive steps, the point of commitment and the fit of the advantage
  (Section~\ref{sec:metrics}).
\item \textbf{An evaluation of twelve credit assigners} against causal
  labels and against human correctness labels. Judges given the outcome
  recover the sign of decisive steps and locate the point of commitment
  well above chance, but recover no advantage magnitude, and their credit
  is mostly the outcome read back: it inverts when the shown outcome is
  false. Showing the judge a few other rollouts of the task helps more
  than any prompt design or a stronger model, and human labels are a
  sound proxy for choosing a culprit finder but not a training signal
  (Section~\ref{sec:results}).
\end{itemize}

%% file: sections/related.tex
\section{Related work}
\label{sec:related}

\paragraph{Credit assignment in RL for LLM agents.}
Methods that sharpen the trajectory-level signal of the GRPO
family~\citep{casurvey2026} split by where the per-step credit comes
from. \emph{Rollout-based} methods estimate it from
further samples of the policy: resampled
continuations~\citep{vineppo2024}, trees of rollouts that share state
prefixes~\citep{rtmc2026}, structure shared across a task's
rollouts~\citep{gigpo2025,salt2026}, process reward models trained on
Monte Carlo targets~\citep{choudhury2025agentprm,agentprm2025promise},
and interventions rolled forward under a reference
policy~\citep{cvtrl2026}. \emph{Judge-based} methods ask a language model
instead: per-step critiques of a solution~\citep{capo2025}, turn-level
rubrics~\citep{turnlevel2025,tarl2025}, generated rubrics whose verdicts
redistribute the trajectory's advantage~\citep{draco2026}, a critic that
reads the trajectory with the gold answer~\citep{criticsearch2025},
checklists of subgoals~\citep{webshepherd2025} and a critic with
privileged information~\citep{sweetrl2025}; ProVer has a judge propose
the segment that separates a rollout group's successes from its
failures and verifies the proposal by rollouts~\citep{prover2026}. Others read credit off the policy's own
likelihoods~\citep{hcapo2026,progressadv2026} or approximate
leave-one-out effects~\citep{c32026,ccpo2026}. In
all of them the credit estimate is a means to a training signal and is
validated, if at all, by downstream task success. Our benchmark makes
the estimate itself the object of evaluation.

\paragraph{Counterfactual ground truth.}
Causal Agent Replay intervenes on a step of a run, re-executes forward
and measures the shift in the outcome distribution; it validates its
estimators on synthetic models and defines the \emph{point of
commitment}, which we adapt to advantages~\citep{car2026}.
AgenTracer annotates failed multi-agent traces by counterfactual replay
and fault injection~\citep{zhang2026agentracer}. Closest to our work,
\citet{zhang2026credit} audit credit signals against executed replay in
a text game with small policies: none of an LLM judge, an
outcome-conditioned likelihood ratio and the policy's own confidence
ranks the turns of a trajectory better than a shuffle of its own values.
We take that finding as the hypothesis to test at scale, with one
reservation: its metric, rank correlation over all turns, is one on
which replay ground truth barely agrees with itself
(Section~\ref{sec:metrics}), so the audit had little power to detect a
judge that works. QVal scores dense supervision signals by rank
correlation with a reference value, obtained by restoring the
environment, forcing an action and rolling out a strong reference
policy, and finds that plain prompting beats more elaborate
signals~\citep{qval2026}. Its target is recoverability under a
near-optimal continuation; ours is the causal effect of the recorded
action on the recorded policy's own chances, and it needs no restorable
simulator.

\paragraph{Benchmarks that score step-level judgements.}
ProcessBench and PRMBench score first-error and step-correctness
judgements on mathematical reasoning~\citep{processbench2024,prmbench2025}.
Who\&When annotates the one step a human holds responsible for a
multi-agent failure and reports that the best judge locates it 14\% of
the time~\citep{zhang2025whowhen}; its prompting strategies are among
our baselines. AgentProcessBench labels 8.5k steps of tool-using
trajectories as correct, neutral or harmful, with two human experts
each~\citep{agentprocessbench2026}. ToolPRMBench and WebRewardBench
score preferences between candidate steps against LLM-voted or
checklist-annotated pairs~\citep{toolprmbench2026,webshepherd2025}.
These labels encode \emph{correctness}: a step is wrong when a careful
reader would say so. Ours encode \emph{effect}: a step is harmful when
the policy's own continuations succeed less often after it. The two can
disagree, a wrong but harmless step being the obvious case, and we use
AgentProcessBench as a second evaluation track to ask whether the two
kinds of label rank credit assigners the same way
(Section~\ref{sec:results}).

%% file: sections/ground_truth.tex
\section{Counterfactual ground truth}
\label{sec:ground_truth}

\begin{figure}[t]
\centering
\resizebox{1.0\linewidth}{!}{\input{figures/resampling}}
\caption{Counterfactual resampling from recorded LLM calls. (a) A run is
recorded once at the chat-completions boundary. To branch at cut $k$,
the harness is started again in a fresh container behind a proxy that
answers every request of depth below $k$ from the recording, matched by
content, and forwards deeper requests to the live model; the harness
re-executes all tool calls, so the environment state at the cut is
rebuilt rather than restored. (b) Branching at cuts $k{-}1$ and $k$ gives
$N$ live continuations each, whose verifier rewards estimate $V_{k-1}$
and $V_k$; their difference is the advantage of the recorded action
$s_k$ against the policy's own alternatives.}
\label{fig:resampling}
\end{figure}
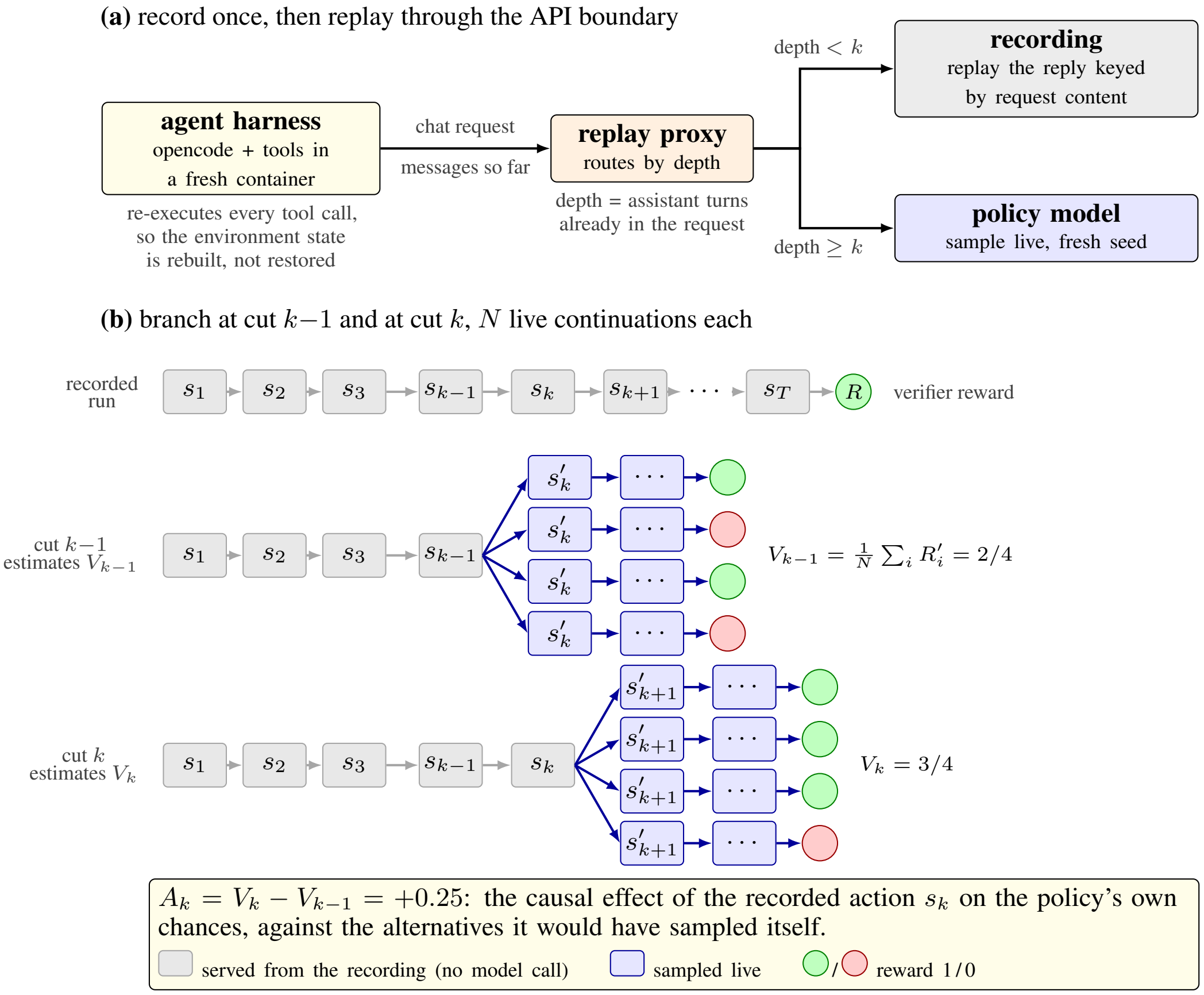

A trajectory is a sequence $(s_0, a_1, s_1, \ldots, a_T, s_T)$ produced
by a fixed policy $\pi$ (an agent harness and a fixed model) on a task
with a deterministic verifier that returns a reward $R \in [0, 1]$; every
task in \bench is scored pass/fail, $R \in \{0, 1\}$. A \emph{step} is one
assistant turn together with the tool calls it issues and their results.
For each step $k$ we estimate two quantities by continuing the trajectory
live from the state after that step:
\begin{align*}
\Vk &= \mathbb{E}\,[\,R \mid \pi \text{ continues from } s_k\,], \\
\Ak &= \Vk - V_{k-1},
\end{align*}
the \emph{value} of the state the step produced and the \emph{advantage}
of the action taken at step $k$ over the on-policy alternatives the same
policy would have sampled there. Because the continuations branched after
step $k-1$ resample step $k$ itself, branching after every step
$k \in \{0, \ldots, T\}$ yields both quantities for every step with no
separate machinery (Figure~\ref{fig:resampling}); $V_0$ is the task's fresh-rollout success rate and
$V_T = R$ is known exactly. With binary rewards each $\Vk$ is a
success rate estimated from $N$ outcomes, with standard error
$\sqrt{\Vk(1-\Vk)/N}$; we attach a Wilson interval to every value and a
normal-approximation interval to every advantage.

\paragraph{Decisive steps.} We call step $k$ \emph{decisive} when the
confidence interval of $\Ak$ excludes zero: at the chosen $N$, the
rollouts establish that taking the recorded action changed the
probability of success, in the direction of the sign of $\Ak$. This is a
statistical property of the label: a step can be decisive for or against
success, a trajectory can have several decisive steps or none, and the
set grows with $N$ as intervals narrow.

\paragraph{Point of commitment.} For a failed trajectory, the
\emph{point of commitment} is the latest decisive step with $\Ak < 0$, the
last action that measurably lost the run; for a successful trajectory it
is the latest decisive step with $\Ak > 0$, the last action that measurably
won it. It is undefined when no step is decisive. This follows Causal
Agent Replay's rule~\citep{car2026}, but on the advantage of the recorded
action rather than on an intervention's effect, and it is the discrete
target on which judges that name one culprit step are scored.

\paragraph{Reliability.} The labels can be checked against themselves,
because they are built from independent rollouts
(Appendix~\ref{sec:analysis}). Eight rollouts per cut already recover the
full-$N$ sign of a decisive step 97--98\% of the time, and 
two disjoint halves of eight agree on the sign of the steps both find
decisive 98\% of the time.

%% file: figures/resampling.tex
\begin{tikzpicture}[
  font=\small,
  stp/.style={draw, rounded corners=1.5pt, minimum width=7.5mm, minimum height=5.2mm, inner sep=1pt, fill=white},
  rec/.style={stp, fill=gray!18, draw=gray!70},
  live/.style={stp, fill=blue!10, draw=blue!60!black},
  ok/.style={circle, draw=green!50!black, fill=green!25, inner sep=0pt, minimum size=4.2mm, font=\scriptsize},
  bad/.style={circle, draw=red!60!black, fill=red!20, inner sep=0pt, minimum size=4.2mm, font=\scriptsize},
  arr/.style={-{Latex[length=1.6mm]}, thick},
  lbl/.style={font=\scriptsize, text=black!75, align=center},
  box/.style={draw, rounded corners=2pt, align=center, inner sep=3pt, minimum height=7mm},
]
\node[font=\small, anchor=west] at (0,1.55) {\textbf{(a)} record once, then replay through the API boundary};
\node[box, fill=yellow!10, text width=3.1cm] (harness) at (1.8,0) {\textbf{agent harness}\\[-1pt]{\scriptsize opencode + tools in a fresh container}};
\node[box, fill=orange!12, text width=2.2cm] (proxy) at (6.7,0) {\textbf{replay proxy}\\[-1pt]{\scriptsize routes by depth}};
\node[box, fill=gray!15, text width=3.4cm] (recording) at (11.4,0.95) {\textbf{recording}\\[-1pt]{\scriptsize replay the reply keyed by request content}};
\node[box, fill=blue!10, text width=3.4cm] (model) at (11.4,-0.95) {\textbf{policy model}\\[-1pt]{\scriptsize sample live, fresh seed}};
\draw[arr] (harness.east) -- node[above, lbl] {chat request} node[below, lbl] {messages so far} (proxy.west);
\draw[arr] (proxy.east) -- ++(0.55,0) |- node[pos=0.6, above, lbl] {depth $<k$} (recording.west);
\draw[arr] (proxy.east) -- ++(0.55,0) |- node[pos=0.6, below, lbl] {depth $\ge k$} (model.west);
\node[lbl, anchor=north, text width=3.6cm] at (harness.south) {re-executes every tool call, so the environment state is rebuilt, not restored};
\node[lbl, anchor=north, text width=2.6cm] at (proxy.south) {depth = assistant turns already in the request};
\node[font=\small, anchor=west] at (0,-2.05) {\textbf{(b)} branch at cut $k{-}1$ and at cut $k$, $N$ live continuations each};
\def\rowA{-2.9}\def\rowB{-4.85}\def\rowC{-7.35}
\node[lbl, anchor=east] at (0.7,\rowA) {recorded\\[-2pt] run};
\foreach \i/\x in {1/1.25, 2/2.2, 3/3.15} { \node[rec] (r\i) at (\x,\rowA) {$s_{\i}$}; }
\node[rec] (rk1) at (4.3,\rowA) {$s_{k-1}$};
\node[rec] (rk) at (5.4,\rowA) {$s_{k}$};
\node[rec] (rk2) at (6.5,\rowA) {$s_{k+1}$};
\node at (7.35,\rowA) {$\cdots$};
\node[rec] (rT) at (8.2,\rowA) {$s_{T}$};
\node[ok] (rR) at (9.1,\rowA) {$R$};
\foreach \a/\b in {r1/r2, r2/r3, r3/rk1, rk1/rk, rk/rk2, rT/rR} { \draw[arr, gray!70] (\a) -- (\b); }
\draw[arr, gray!70] (rk2) -- (7.05,\rowA);
\draw[arr, gray!70] (7.65,\rowA) -- (rT);
\node[lbl, anchor=west] at (9.45,\rowA) {verifier reward};
\node[lbl, anchor=east] at (0.7,\rowB) {cut $k{-}1$\\[-2pt] estimates $V_{k-1}$};
\foreach \i/\x in {1/1.25, 2/2.2, 3/3.15} { \node[rec] (a\i) at (\x,\rowB) {$s_{\i}$}; }
\node[rec] (ak1) at (4.3,\rowB) {$s_{k-1}$};
\foreach \a/\b in {a1/a2, a2/a3, a3/ak1} { \draw[arr, gray!70] (\a) -- (\b); }
\foreach \j/\dy/\sty in {1/0.93/ok, 2/0.31/bad, 3/-0.31/ok, 4/-0.93/bad} {
  \node[live] (a\j s) at (5.6,\rowB+\dy) {$s'_{k}$};
  \node[live] (a\j t) at (6.7,\rowB+\dy) {$\cdots$};
  \node[\sty] (a\j o) at (7.6,\rowB+\dy) {};
  \draw[arr, blue!60!black] (ak1.east) -- (a\j s.west);
  \draw[arr, blue!60!black] (a\j s) -- (a\j t);
  \draw[arr, blue!60!black] (a\j t) -- (a\j o);
}
\node[lbl, anchor=west, text=black] at (7.95,\rowB) {$V_{k-1} = \tfrac{1}{N}\sum_{i} R'_i = 2/4$};
\node[lbl, anchor=east] at (0.7,\rowC) {cut $k$\\[-2pt] estimates $V_{k}$};
\foreach \i/\x in {1/1.25, 2/2.2, 3/3.15} { \node[rec] (b\i) at (\x,\rowC) {$s_{\i}$}; }
\node[rec] (bk1) at (4.3,\rowC) {$s_{k-1}$};
\node[rec] (bk) at (5.4,\rowC) {$s_{k}$};
\foreach \a/\b in {b1/b2, b2/b3, b3/bk1, bk1/bk} { \draw[arr, gray!70] (\a) -- (\b); }
\foreach \j/\dy/\sty in {1/0.93/ok, 2/0.31/ok, 3/-0.31/ok, 4/-0.93/bad} {
  \node[live] (b\j s) at (6.7,\rowC+\dy) {$s'_{k+1}$};
  \node[live] (b\j t) at (7.8,\rowC+\dy) {$\cdots$};
  \node[\sty] (b\j o) at (8.7,\rowC+\dy) {};
  \draw[arr, blue!60!black] (bk.east) -- (b\j s.west);
  \draw[arr, blue!60!black] (b\j s) -- (b\j t);
  \draw[arr, blue!60!black] (b\j t) -- (b\j o);
}
\node[lbl, anchor=west, text=black] at (9.05,\rowC) {$V_{k} = 3/4$};
\node[box, fill=yellow!10, anchor=north west, text width=12.3cm, align=left] at (0.7,-8.7)
  {$A_k = V_k - V_{k-1} = +0.25$: the causal effect of the recorded action $s_k$ on the policy's own chances, against the alternatives it would have sampled itself.\\[2pt]
   {\scriptsize \tikz\node[rec, minimum width=4mm, minimum height=3mm]{};\ served from the recording (no model call)\qquad
    \tikz\node[live, minimum width=4mm, minimum height=3mm]{};\ sampled live\qquad
    \tikz\node[ok, minimum size=3mm]{};\,/\,\tikz\node[bad, minimum size=3mm]{};\ reward 1\,/\,0}};
\end{tikzpicture}

%% file: sections/benchmark.tex
\section{The \bench dataset}
\label{sec:benchmark}

\bench labels three benchmarks of tool-using data work:
DABStep, 450 questions over a payments dataset answered with code~\citep{egg2025dabstep};
LakeQA-mini, the 135-task subset of a data-lake question-answering
benchmark whose answers require locating and joining files in a lake of
open-government data~\citep{wang2026lakeqa}; and the 400 verified tasks
of SpreadsheetBench, spreadsheet manipulations checked cell by cell
against a reference workbook~\citep{ma2024spreadsheetbench}. The policy
is one harness, opencode, with one model, GPT-5.6 luna, unmodified
except for the path-sorted search wrapper of Appendix~\ref{sec:replay}.

\begin{table}[t]
\centering
\small
\caption{The dataset. Kept: passed the screen of Section~\ref{sec:benchmark}. Fully labelled: every step has a value and an advantage. Decisive: the advantage interval excludes zero. The full table, with replay fidelity and cost labels, is Table~\ref{tab:dataset-full}.}
\label{tab:dataset}
\begin{tabular}{lrrrr}
\toprule
 & LakeQA-mini & DABStep & SpreadsheetBench & total \\
\midrule
tasks recorded & 135 & 450 & 400 & 985 \\
recorded success rate & 0.61 & 0.51 & 0.76 & \\
kept by the screen & 108 & 300 & 167 & 575 \\
trajectories with any label & 132 & 450 & 398 & 980 \\
fully labelled trajectories & 101 & 108 & 155 & 364 \\
steps with an advantage & 722 & 1125 & 742 & 2589 \\
decisive steps ($+$ / $-$) & 64 (26 / 38) & 154 (64 / 90) & 95 (61 / 34) & 313 \\
trajectories with a point of commitment & 28 & 90 & 75 & 193 \\
\bottomrule
\end{tabular}
\end{table}

\paragraph{Protocol.}
Each task was recorded once, replayed to completion as a fidelity
canary, and converted to a trajectory; then every task received eight
fresh rollouts (cut 0) for the screen below, and every kept trajectory
received 16 rollouts at every cut of its replay-clean prefix. Rollouts
whose prefix diverged from the recording, or that ended before reaching
the cut, are excluded; an agent timeout or crash after the cut counts as
a failed continuation. Replay at the chat-completions boundary holds up
in practice: 913 of the 985 recordings (93\%) replay to completion
against their own model outputs, and 97\% of the 41{,}760 rollouts
branched at later cuts reproduce the recorded prefix exactly (95--99\% by
benchmark; Appendices~\ref{app:tool} and~\ref{sec:replay}). Table~\ref{tab:dataset} summarises the labels.

\paragraph{Which trajectories carry signal.}
\label{sec:selection}
A step carries measurable credit only if the outcome is still in doubt
around it. If the policy solves a task on essentially every attempt, or
on none, every $\Vk$ along the trajectory is near 1 or near 0, every
advantage is near 0, and no number of rollouts will separate one step
from another. The dataset therefore selects trajectories in two stages. Cut 0, a
fresh rollout of the task with no replay, estimates the task's own
success rate $V_0$ for the whole candidate pool, and only trajectories
that pass a screen receive rollouts at deeper cuts. The screen keeps a
trajectory when $0.1 < V_0 < 0.9$, or when the cost of its fresh
rollouts varies (a coefficient of variation of at least 0.3), since the
same rollouts also label each step with a \emph{cost} advantage, the
tokens it saved or wasted, which is informative exactly where success is
settled (Appendix~\ref{sec:cost}). Even after the screen decisive steps
are sparse: one labelled step in eight, and 181 of the 364 fully
labelled trajectories contain none.

%% file: sections/metrics.tex
\section{Measuring credit assignment}
\label{sec:metrics}

\paragraph{Rank correlation is the wrong metric.}
Benchmarks built on human or constructed labels score a discrete
decision, the first erroneous step or the culprit of a failure, with
accuracy or F1. The two studies with executed ground truth, the replay
audit of \citet{zhang2026credit} and QVal~\citep{qval2026}, have a
continuous target and score a signal by its \emph{rank correlation} with
it. %
Rank correlation asks a signal to reproduce the order of \emph{every} pair of
items, and for step-level credit of an LLM policy most pairs have no
real order to reproduce: the true differences are tied or smaller than
the sampling noise of the estimate, so the reference ordering of those
pairs is decided by noise and no predictor can match it. On our ground
truth two disjoint halves of the rollouts rank the steps of a trajectory
at a Spearman correlation of 0.27--0.48, and 0.23--0.41 at the audit's
budget, which turns the audit's negative result into a low-power
comparison; the same halves agree on the sign of the steps both find
decisive 95--98\% of the time. Appendix~\ref{app:rankmetrics} gives the
analysis and finds the same effect in QVal's released labels.

\paragraph{Metrics.}
We report three metrics, for the two uses of credit once a run has
ended, training and attribution; each is pooled over trajectories and
reported with its chance level.
\emph{Affine-fit MSE}, for credit as a training signal: the mean squared
error of the true advantage after the best affine rescaling of the
prediction, since a surrogate advantage is free in scale but not in
direction or relative magnitude. The advantage intervals set a noise
floor that no predictor can beat, and we also give the fit's $R^2$.
\emph{Sign accuracy on decisive steps}, also for training: the fraction
of decisive steps whose predicted advantage has the right sign. A
judge that leaves a step at zero has abstained rather than erred, so we
report beside it the \emph{coverage}, the share of decisive steps
credited with a confident sign ($|\hat A_k| > 0.1$), the accuracy on
those covered steps, and the \emph{wrong-sign rate}, the share of
decisive steps given confident credit of the opposite sign, which is
the harm a wrong gradient does.
\emph{Point of commitment}, for failure attribution and debugging:
whether the step a method ranks first, or in its top three, is the
trajectory's point of commitment, with chance $1/T$ and $3/T$ for a
trajectory of $T$ steps.
The appendices add metrics for filtering harmful steps
(Appendix~\ref{app:results}), for selecting actions and abandoning runs
without the outcome (Appendix~\ref{sec:blind}), and for cost
(Appendix~\ref{sec:cost}).

%% file: sections/baselines.tex
\section{Baseline credit assigners}
\label{sec:baselines}

The literature offers no released, standalone scorer of agent steps: the
credit methods of Section~\ref{sec:related} are training recipes whose
credit is an artefact of the run. What is reusable is prompt
\emph{designs}, and in two cases the published prompts themselves. We
implement the baselines of Table~\ref{tab:baselines} on one interface:
two published judge prompts are ported with only their domain text
changed, two published schemes are re-implemented, and the rest are
designs a practitioner would try first. The published designs each come
with evidence against a different target and have not been compared on
a common ground truth; Appendix~\ref{app:baselines} reviews that
evidence and describes every assigner in full.

\begin{table}[t]
\centering
\small
\caption{Baseline credit assigners, grouped by how they read the trajectory. Calls are LLM calls for a trajectory of $T$ steps. Full designs and sources are in Appendix~\ref{app:baselines}.}
\label{tab:baselines}
\begin{tabularx}{\linewidth}{l>{\raggedright\arraybackslash}Xc}
\toprule
assigner & design & calls \\
\midrule
outcome, prior, position & model-free floors: the recorded reward on every step, the dataset success rate, a ramp to the reward that penalises tool errors & 0 \\
\midrule
single\_pass & whole trajectory; a value and an advantage per step (ours) & 1 \\
ternary & whole trajectory; $+1$/$0$/$-1$ per step, AgentProcessBench's rubric~\citep{agentprocessbench2026} & 1 \\
tarl & whole trajectory; marks the one primary deviation, TARL's prompt~\citep{tarl2025} & 1 \\
checklist & subgoal checklist from the task, status after each step, after Web-Shepherd~\citep{webshepherd2025} & 2 \\
\midrule
stepwise & one prefix at a time; $P(\text{success})$ after each, advantage by difference & $T{+}1$ \\
counterfactual & one prefix at a time; names the likely alternative action and compares $P(\text{success})$ after each (ours) & $T$ \\
\midrule
whowhen\_aao & whole trajectory; names the one responsible step, Who\&When's prompt~\citep{zhang2025whowhen} & 1 \\
whowhen\_sbs & walks the prefixes and stops at the first decisive mistake, Who\&When's method & $\le T$ \\
\midrule
group & single\_pass shown $K{=}3$ other runs of the same task with their rewards (ours) & 1 \\
ensemble & mean of single\_pass, ternary, stepwise, tarl and checklist & $T{+}6$ \\
\bottomrule
\end{tabularx}
\end{table}

\paragraph{Interface and conditions.}
An assigner receives a trajectory and returns, for every step, a value
$\hat V_k \in [0,1]$, an advantage $\hat A_k \in [-1,1]$, or a label in
$\{+1, 0, -1\}$. Fixed rules, the same for every assigner, derive the
fields a judge does not produce: an advantage from consecutive values, a
label from the advantage with a dead zone of 0.1, an advantage of
$\pm 1$ from a label alone. In the \emph{hindsight} condition the judge
sees the recorded outcome, the reference answer when the task has one,
and any agent error; in the \emph{blind} condition these are removed and
the prompts say so. Hindsight is the natural setting for training and
attribution; credit used during an episode must be computed blind.
Every judge runs on two models, GPT-6 luna and
Claude Sonnet 5.5.

\paragraph{The group judge.}
One design uses more than the trajectory. The \emph{group} judge is the
single-pass judge shown, in addition, $K$ other runs of the same task by
the same policy with their rewards, the fresh cut-0 rollouts of
Section~\ref{sec:benchmark} rendered compactly; it credits the recorded
run only. This is the input a GRPO-style trainer has at hand, and the judge
tests whether the contrast can be used. Blind, the runs are chosen
without reference to the recorded outcome, so that the choice cannot
leak it.

%% file: sections/results.tex
\section{Results}
\label{sec:results}

Every assigner was run on all 980 labelled trajectories.
\emph{Track A} scores its credit against the causal labels;
\emph{Track B} scores its ternary labels against the human labels of
AgentProcessBench. Unless stated the judge model is GPT-6 luna and the
condition is hindsight. The 95\% paired-bootstrap intervals over
trajectories are about $\pm 0.05$ for sign accuracy and $\pm 0.07$ for
point of commitment. Appendix~\ref{app:results} tabulates every metric and
Appendix~\ref{app:datasets} breaks the results down by benchmark.

\begin{figure}[t]
\centering
\includegraphics[width=0.92\linewidth]{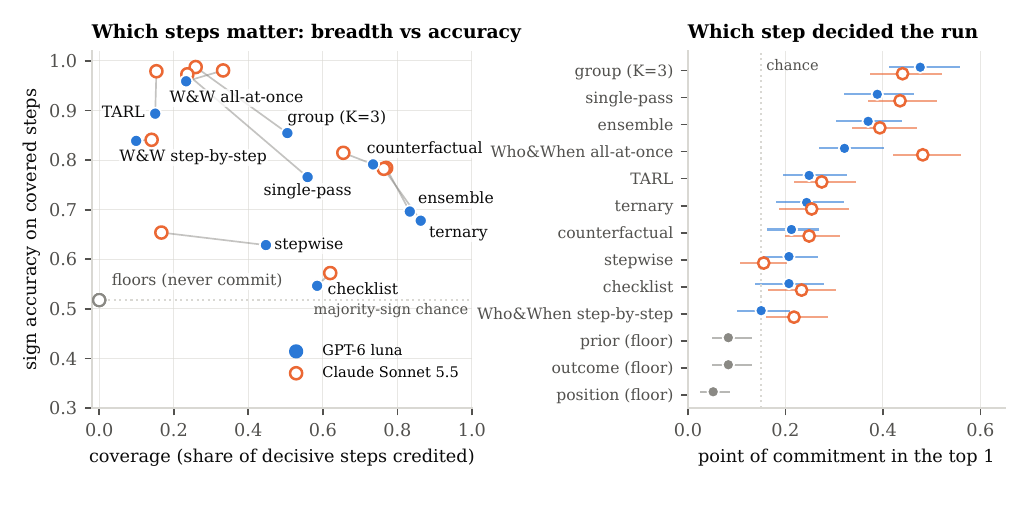}
\caption{%
Left: for each assigner, the share of decisive steps it credits with a confident sign against its sign accuracy on those steps; filled points are GPT-6 luna and carry the labels, hollow points are Claude Sonnet 5.5, and the line joins the two runs of one assigner. 
Right: how often the point of commitment is the step the assigner ranks first, one marker per model, rows ordered by GPT-6 luna; whiskers are 95\% paired-bootstrap intervals over trajectories.}
\label{fig:hindsight}
\end{figure}

\paragraph{Judges find the sign of decisive steps, given the outcome.}
The counterfactual judge assigns the right sign to 79\% of the decisive
steps it credits with a confident sign, and it credits 73\% of them; the
single-pass judge is right on 77\% of the 56\% it covers
(Figure~\ref{fig:hindsight}, left). The majority sign is right 52\% of
the time. The three attribution-style judges, the two Who\&When ports
and TARL, are accurate on the steps they mark, 84--96\%, but mark only
10--23\% of the decisive steps: they name one step per trajectory and
leave the rest at zero. No judge is both broad and accurate.

\paragraph{No judge recovers the size of an advantage.}
The affine-fit mean squared error of every single-trajectory judge sits
at the variance of the advantage itself, 0.035--0.037 against a noise
floor of 0.013, and the best coefficient of determination is 0.064
(single-pass; 0.058 for counterfactual). Each judge's credit rises with the
true advantage in expectation, but none has its scale: the single-pass
judge compresses almost every step into a narrow band, and the
counterfactual judge spans the whole range at every value of the
advantage (Figure~\ref{fig:scatter}, Appendix~\ref{app:magnitude}). For
RL training, a judge-derived surrogate advantage therefore carries
direction on the steps the judge is confident about and noise
elsewhere. Magnitude is the part of credit assignment with the most room
to improve, and the ground truth here is what lets a method show that
it has.

\paragraph{Locating the point of commitment.}
The single-pass judge ranks the point of commitment first in 39\% of the
trajectories that have one and within its top three in 70\%, against
chance levels of 15\% and 44\% (Figure~\ref{fig:hindsight}, right). The
all-at-once Who\&When port reaches 32\%, the step-by-step port 15\%,
which is chance. Who\&When reports the opposite order on its own
human-annotated culprit steps; against a causal target the judge that
sees the whole trajectory does better than the one asked to raise an
alarm at the first suspicious step, and the alarm is raised too early.

\begin{figure}[t]
\centering
\includegraphics[width=0.72\linewidth]{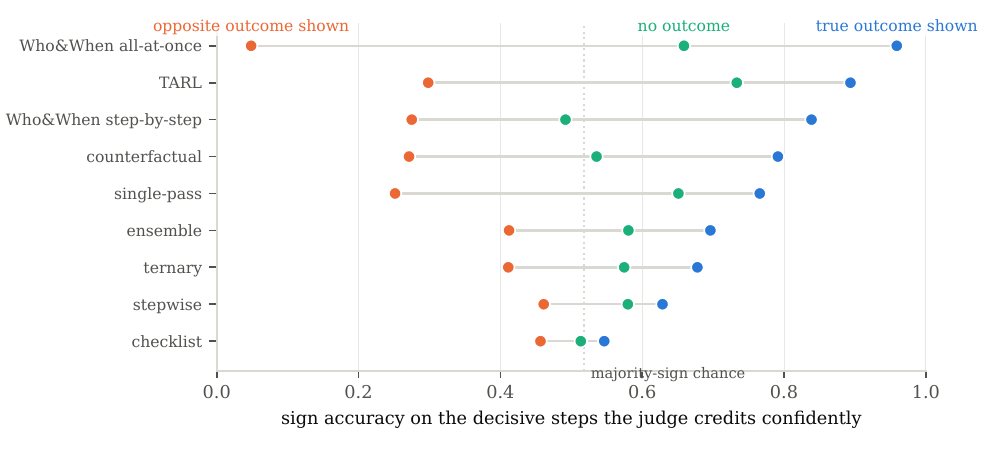}
\caption{Sign accuracy on the decisive steps each judge credits confidently when shown the true outcome, no outcome, and the opposite outcome. Shown a false outcome, every judge's accuracy inverts rather than degrades: the credit is the outcome read back into the steps. The blind marks are the part of the signal that comes from the steps themselves. GPT-6 luna; intervals are in Table~\ref{tab:flipped}.}
\label{fig:conditions}
\end{figure}

\paragraph{The outcome, read back.}
If a hindsight judge's credit came from the steps, showing it a false
outcome would cost it some accuracy; if the credit came from the
outcome, the accuracy would invert. Figure~\ref{fig:conditions} shows
that it inverts. Given the opposite outcome every judge falls not to
chance but far below it: the all-at-once Who\&When port goes from 96\%
to 5\% on the decisive steps it marks, TARL from 89\% to 30\%, the
counterfactual judge from 79\% to 27\%, single-pass from 77\% to 25\%,
and point-of-commitment accuracy drops to or below chance for all of
them. The hindsight credit is the shown outcome propagated backwards to
the steps that look responsible for it. This is not judge noise: run
twice, the judges agree with themselves on the sign of 87--100\% of the
decisive steps both runs credit (Table~\ref{tab:judgenoise}).

\paragraph{Without the outcome, little is left.}
The blind condition measures the part of the signal that is in the
steps themselves, and it is the smaller part. Sign accuracy on covered
decisive steps falls to 0.49--0.73 for the single-trajectory judges; the
counterfactual judge, the most accurate under hindsight, commits blind
to 85\% of decisive steps and is right on 54\% of them. The single-pass
judge keeps a modest edge on the point of commitment (0.29 in the top
one, against a chance of 0.15). On GPT-6 luna no single-trajectory judge's blind value
estimate beats a constant, the dataset success rate, so none can serve
as a stopping signal. Blind judges can still choose among sampled next actions: the pick of
a judge that compares the candidates side by side is worth one to two
points of success probability per decision over a random pick
(Appendix~\ref{sec:blind}).

\paragraph{A judge that sees the group.}
The group judge changes the picture more than any prompt design. Shown
three other runs of the task with their rewards, the single-pass prompt
under hindsight ranks the point of commitment first 0.48 of the time
(0.39 without the group) and is right on 85\% of the decisive steps it
credits confidently (77\%) while covering half of them; its $R^2$ rises
from 0.06 to 0.10. Blind, it is the best assigner on sign accuracy (0.65
against 0.55 for single-pass) and on the point of commitment (0.36 in
the top one against 0.29). One other run
establishes no difference from the single-pass judge, three do, and
eight add nothing to three (Appendix~\ref{app:group}). A GRPO group of a handful of rollouts is
therefore the right input for a judge, and it costs \$0.002 per
trajectory on GPT-6 luna.

\paragraph{A stronger judge is more selective, not more knowledgeable.}
The same assigners were run with Claude Sonnet 5.5
(Figure~\ref{fig:hindsight}, hollow markers). The stronger model does
not attribute better in the sense that matters most: decisive sign
accuracy, where an abstention counts as wrong, falls for the
graded judges (single-pass 0.68 to 0.62, counterfactual 0.74 to 0.65), no single-trajectory judge's $R^2$ passes 0.09,
and the two models order the judge designs alike (Kendall 0.89 on sign
accuracy, 0.83 on point of commitment), so the prompt matters more than
the model running it. What changes is the operating point. Sonnet
commits on far fewer decisive steps, single-pass coverage dropping from
0.56 to 0.24, and is far more accurate on those it commits to, 0.97
against 0.77. Its group judge is the most accurate configuration in the
benchmark on the steps it credits, 99\% on the 26\% of decisive steps it
commits to, with the best magnitude fit ($R^2$ 0.14), at \$0.03 per
trajectory. A stronger model is more careful about which steps it
names without knowing more about which steps decided the run.

\begin{figure}[t]
\centering
\includegraphics[width=0.76\linewidth]{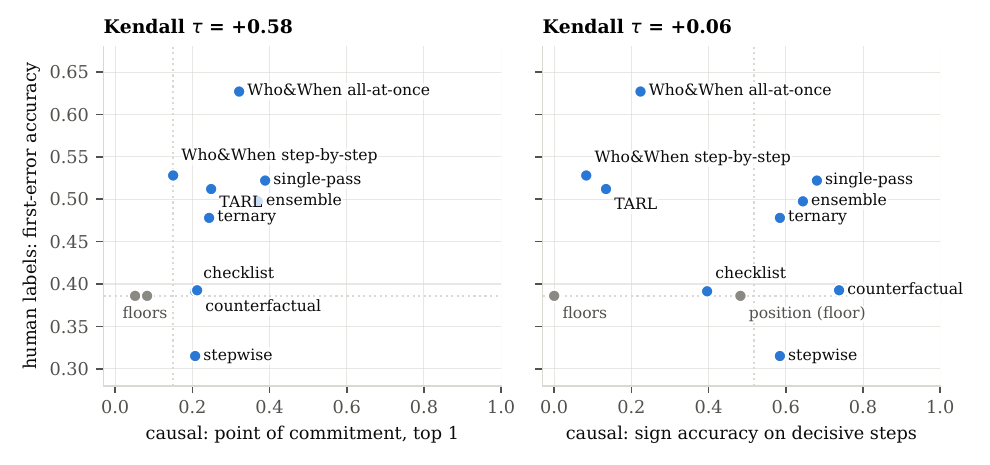}
\caption{Human labels against causal labels. Each point is an assigner; the vertical axis is its first-error accuracy on AgentProcessBench's human labels, the horizontal axis a Track A metric. The two kinds of label order the assigners alike on finding the step that decided a run (left) and not at all on the sign of a step's credit (right). Dotted lines are chance levels; grey points are the model-free floors. GPT-6 luna, hindsight.}
\label{fig:tracks}
\end{figure}

\paragraph{Human correctness labels against causal labels.}
The same assigners, unchanged, were run on AgentProcessBench's 1,000
trajectories and scored against its 8,509 human step labels with its own
metrics (Appendix~\ref{app:trackb}). The all-at-once Who\&When port is
the best assigner there in both conditions (first-error accuracy 0.63
under hindsight). The two kinds of label rank the assigners alike only in part
(Figure~\ref{fig:tracks}). Track B's first-error accuracy
orders the assigners like Track A's attribution metric, with a Kendall
correlation of 0.58 with point of commitment in the top one. It does
not order them like Track A's decisive-step sign accuracy (0.06). The
two largest disagreements are instructive. The counterfactual judge has the best sign accuracy
under causal labels and is near the bottom under human labels
(first-error 0.39): a judge that imagines an alternative and compares
outcomes is answering a causal question that the human annotators were
not asked. The step-by-step Who\&When port is the reverse, second under
human first-error (0.53) and at chance on the causal point of
commitment (0.15): the first step a reader would call a mistake is often
not the step after which the policy's chances fell, because the policy
recovers from most mistakes. A human-labelled set like
AgentProcessBench is therefore a fair proxy for choosing a
culprit-finding judge and an unreliable one for choosing a credit signal
for training, which is where the sign of every step matters.

%% file: sections/conclusion.tex
\section{Conclusion}
\label{sec:conclusion}
\label{sec:limitations}

Credit assignment can be evaluated directly. Replaying a recorded run at
the chat-completions boundary and continuing it live gives the value of
every prefix and the advantage of every action for an unmodified
harness: 97\% of branched rollouts reproduce their recorded prefix
exactly, and the labels agree with themselves on the steps that matter. Against these labels, the best
single-trajectory LLM judges, shown the outcome, recover the sign of a
decisive step's advantage on 77--79\% of the steps they commit to and
locate the point of commitment in 39\% of trajectories. They do
not recover the size of an advantage, and their credit is largely the
outcome read back into the steps: shown a false outcome their accuracy
inverts, and shown none it falls towards chance.
Showing the judge other rollouts of the same task, the
group a GRPO-style trainer already holds, makes it more accurate on the
steps it commits to and better at locating the point of commitment, with
or without the outcome; a stronger judge model does not know more, but commits to
fewer steps and is right about them. Human step-correctness labels rank judges as causal labels do
for finding the step that decided a run, but not for the sign of
a step's credit, which a training signal needs. In practice,
a judge-derived advantage is best used as a sparse, sign-only signal,
computed with the rollout group in view.

\paragraph{Limitations.}
The advantage compares the recorded action with what the same policy
would have sampled, not with a better policy's. The labels come from one harness and one policy model
on three data-work benchmarks with binary rewards. At $N{=}16$ only large
effects are decisive, and steps beyond a prefix that fails to replay
are not labelled. Advantage magnitude and step cost
(Appendix~\ref{sec:cost}) remain open.

%% file: sections/appendix_tool.tex
\section{The \texttt{cb} toolkit: labelling any Harbor dataset}
\label{app:tool}

Everything in this paper that turns a benchmark into value and advantage
labels is one command-line tool, \texttt{cb}, released with the dataset.
It takes a Harbor-compatible~\citep{harbor2026} task directory and a Harbor job
configuration (the policy model, container mounts, agent options) and
produces, without modification to the harness or the tasks, recorded
trajectories, counterfactual rollouts at chosen steps, and trajectories
annotated with $\Vk$, $\Ak$, their intervals and the cost quantities of
Appendix~\ref{sec:cost}. This appendix documents the pipeline as it was
run for \bench; the repository's README covers installation.

\paragraph{Requirements.}
A host with Harbor and a container runtime (we use rootless podman), an
OpenAI-compatible chat-completions endpoint for the policy model, and an
agent that reads its base URL from the environment. Harbor's opencode
agent is what we ran; any Harbor agent works if every model call passes
through the endpoint the proxy fronts. The proxy itself is a single
standard-library Python file, and the rest of the tool is a small package.

\subsection{Pipeline}

Table~\ref{tab:cbcommands} lists the commands in the order they are used.
Three of them do the work: \texttt{record}, \texttt{branch} and
\texttt{label}. The others verify, inspect, or feed the judges.

\begin{table}[h]
\centering
\small
\caption{\texttt{cb} commands. Run directories hold everything a command
produced, so any stage can be re-run or resumed.}
\label{tab:cbcommands}
\begin{tabularx}{\linewidth}{lX}
\toprule
command & what it does \\
\midrule
\texttt{cb record} & run the policy over a dataset behind the proxy in record mode; split the stream into per-task recordings; replay each to completion as a fidelity canary; report divergences; convert trials to \texttt{credit-bench-v1} trajectories \\
\texttt{cb map} & verify the step $\leftrightarrow$ recorded-request mapping of a run and index its tasks \\
\texttt{cb branch} & rollouts at cut steps: one Harbor job per round, $N$ trials per (task, cut), prefix served from the recording, continuation sampled live; ledger of outcomes \\
\texttt{cb labels} & summarise a ledger per (task, cut) \\
\texttt{cb label} & ledger $\to$ trajectories with $\Vk$, $\Ak$, intervals, cost, point of commitment \\
\texttt{cb samplesize} & subsampling curves and split-half reliability of a ledger (Appendix~\ref{sec:samplesize}) \\
\texttt{cb resample-review} & how often the live continuation repeats the recorded action (Appendix~\ref{sec:resample}) \\
\texttt{cb judge} & run credit assigners over trajectories, blind or hindsight, with a call cache \\
\texttt{cb apb-convert}, \texttt{apb-score} & the AgentProcessBench track (Section~\ref{sec:results}) \\
\texttt{cb skills-plan}, \texttt{skills-compare} & a downstream skill-induction application \\
\bottomrule
\end{tabularx}
\end{table}

\paragraph{Job configuration.}
The only dataset-specific input is Harbor's own job configuration. The
one used for LakeQA is complete as shown: a read-only mount of the data
lake and the policy model.
\begin{code}
environment:
  mounts_json:
    - {type: bind, source: /data/lakeqa/data, target: /workspace/datasets, read_only: true}
agents:
  - name: opencode
    model_name: gpt-5.6-luna
\end{code}
\texttt{cb} rewrites two settings before handing the configuration to
Harbor: retries are set to zero, because a retried trial would produce a
second recording of the same task and make attribution by conversation
root ambiguous, and \texttt{PYTHONHASHSEED} is pinned so that any Python
the agent runs iterates sets and dictionaries in the same order in every
container. It also swaps the agent class for a subclass that installs a
path-sorted \texttt{ripgrep} wrapper at setup time (Appendix~\ref{sec:replay});
the option \texttt{--agent-import-path} selects another class or the
stock agent.

\paragraph{Recording.}
The command
\begin{code}
cb record jobs/rec-lakeqa --dataset datasets/lakeqa --config harbor/record-lakeqa.yaml \
    --port 8975 --n-concurrent 6 --harbor ~/harbor/.venv/bin/harbor
\end{code}
starts the proxy in record mode on the host, runs Harbor over the
dataset with the agent's base URL pointed at the proxy, and then runs the
four cheap phases: \emph{split} groups the request stream into one
recording per conversation root (the first user message, which carries the
task instruction), \emph{replay} runs every task once more with the proxy
answering only from the recording, \emph{analyze} compares the two runs
request by request and reward by reward, and \emph{convert} writes one
trajectory file per task. The run directory keeps the Harbor trials of both
runs, the recordings, a divergence table (which request first missed, at
what depth, and the minimal diff) and a summary; \texttt{--phases} re-runs
any subset. A task whose replay diverges before its last step is still
converted, with the first divergent depth stored in the trajectory, so that
later cuts can be restricted to the clean prefix.

\paragraph{Branching.}
The command
\begin{code}
cb branch jobs/rec-lakeqa --dataset datasets/lakeqa --config harbor/record-lakeqa.yaml \
    --out jobs/labels-lakeqa --cuts cuts.json --n 16 --n-concurrent 6 --port 8975 \
    --agent-import-path credit_bench.harbor_agent:DeterministicOpenCode
\end{code}
takes a JSON map from task to cut steps and runs them in rounds: round $i$
covers the $i$-th cut of every task that still has one, as a single Harbor
job with $N$ attempts per task. Before each round the tool writes a
\emph{branch specification}, a map from conversation root to cut step, and
starts the proxy in branch mode with the recordings of that round's tasks.
No trial carries any identifier: the proxy recognises the task from the
request's first user message and the position from the number of
assistant messages already in the request, so trials of one task run
concurrently and share a proxy with trials of other tasks. Requests below
the cut are answered from the recording without consuming it; the request
at the cut is checked against the recording (a mismatch marks the trial as \texttt{invalid\_prefix}) and then forwarded live, as is everything deeper;
live replies are recorded and tagged as branch traffic. A task whose
prefix cannot be reproduced at round $i$ is dropped from every deeper
round, since deeper cuts share the failing prefix. Rounds already run are
skipped on a restart, and \texttt{--min-valid} re-runs a (task, cut) whose
valid sample fell short.

Every trial becomes one row of the ledger \texttt{labels.jsonl}:
\begin{code}
{"task": "dabstep-1485", "cut_step": 3, "n_steps": 6, "trial": "dabstep-1485__29qevRG",
 "reward": 0.0, "status": "ok", "prefix_match": true, "live_requests": 3,
 "total_prompt_tokens": 86574, "total_cached_tokens": 78156, "total_completion_tokens": 714,
 "total_steps": 6, "round": 3, "ts": "2026-09-17T23:30:39+00:00"}
\end{code}
Statuses other than \texttt{ok} are \texttt{invalid\_prefix},
\texttt{duplicate\_sample} (two live continuations of one cut with
identical first actions and identical token counts, which we observed only
when the upstream gateway served a cached reply) and
\texttt{agent\_error:<type>}; \texttt{cb label} treats an agent error
after the cut as a failed continuation by default, since a timeout or a
crash is an outcome of the policy's own decision, and the flag
\texttt{--no-errors-as-failure} drops such rows instead.

\paragraph{Labels.}
The command
\begin{code}
cb label jobs/labels-lakeqa/labels.jsonl jobs/rec-lakeqa/trajectories --out data/lakeqa
\end{code}
groups the ledger by (task, cut), estimates $\Vk$ from the valid rows,
and writes each trajectory back with a \texttt{ground\_truth} block on
every labelled step, a \texttt{value\_0} block for the task, and the
derived point of commitment:
\begin{code}
"ground_truth": {"n": 32, "successes": 1, "value": 0.031, "ci_low": 0.006, "ci_high": 0.157,
  "advantage": -0.324, "advantage_ci": [-0.502, -0.145], "decisive": true,
  "cost": {"ite": 43967, "ite_ci": [40178, 47757], "usd": 0.0303, "prefix_ite": 25644,
           "remaining_ite": 18323, "cost_adv_ite": 1522, "cost_adv_rel": 0.039,
           "cost_decisive_ite": false, "substantial": false, ...}}
\end{code}
Binary rewards get a Wilson interval on $\Vk$ and a normal interval on
$\Ak$ from the binomial variances; graded rewards get $t$-intervals from
the sample variances (Section~\ref{sec:ground_truth}). Cost fields are in
input-token equivalents and in dollars at the prices given to the tool;
\texttt{--lambda} adds the utility $\Vk - \lambda C_k$.

\subsection{What is harness-specific}

Four things in the tool know about opencode, and each is a single
replaceable piece.
\begin{itemize}
\item \textbf{Depth.} The position of a request in its conversation is the
  count of assistant messages it carries. This holds for any harness that
  sends the full history on every call, which is the chat-completions
  convention.
\item \textbf{Normalisation rules.} Replay matches requests by the content
  the model sees, after rewriting fields that vary between runs but carry
  no task information. The shipped rules are the wall-clock date opencode
  stamps into its system prompt, the per-session identifiers in its
  truncated-output notices and subtask results, Python's object addresses
  in printed representations, and the order of file listings from its glob
  tool. Each is a named regular expression or a structural rewrite, chosen
  on the proxy command line, and each was admitted only after a divergence
  analysis showed it to be harness noise (Appendix~\ref{sec:replay}).
\item \textbf{The deterministic agent.} A Harbor agent subclass that
  installs \texttt{rg --sort=path} on the container's path, so that
  truncated search results contain the same set of files in every
  container. Another harness with the same problem needs the same
  ten-line subclass.
\item \textbf{The base URL.} Containers reach the proxy through the
  environment variable opencode reads for its provider configuration;
  \texttt{cb} sets it from \texttt{--port} and \texttt{--base-url}.
\end{itemize}
Nothing else in the tool depends on the harness, the agent's tools, the
task format beyond Harbor's, or the verifier.

\subsection{Cost and throughput}

At six concurrent trials on one 24-core host, a round of rollouts on
DABStep or LakeQA ran at 300--340 trials per hour and on SpreadsheetBench
at about 140; recording a dataset costs one trial per task plus the
replay canary. With \texttt{gpt-5.6-luna} as the policy a rollout cost
\$0.02--0.04, so labelling one trajectory at every step with $N{=}16$
costs on the order of a dollar. The proxy adds under 15\,ms per request.
Two properties of the upstream gateway matter in practice: a response
cache keyed on the request body makes identical live continuations
identical, which the tool defeats by drawing a random seed and jittering
the token limit on live requests and detects as duplicate samples, and a
team-level request rate limit that bursts of concurrent trial starts
exceed, which the agent's own retries absorb.

%% file: sections/appendix_replay.tex
\section{Replay at the LLM boundary}
\label{sec:replay}

Branching (Section~\ref{sec:ground_truth}) needs the environment state
after step $k$ of a recorded run. We never save that state. The harness
is started again in a fresh container behind a proxy that answers every
model request of depth below $k$ from the recording, so the harness
re-executes its own tool calls and rebuilds the state; the alternative,
checkpointing a container mid-run and restoring it $N$ times, would
couple the benchmark to one container runtime and would not reproduce
anything the harness holds in process. The price of rebuilding is that
the replayed run must make exactly the model requests the recording
answered, and this appendix describes what it takes to make that true:
how requests are matched, the few normalization rules we admit, the
environment fixes that remove most of the remaining nondeterminism, and
the divergence classes that are left.

\paragraph{Matching.}
The proxy sits at the chat-completions boundary and records every
request body and its streamed response. A replayed request is
canonicalized (JSON parsed, the normalization rules below applied, keys
sorted) and hashed; the replay index maps each hash to a first-in,
first-out queue of the recorded responses with that hash. A hit pops the
queue; a miss is a divergence. Content addressing rather than sequence
order is what tolerates the harness's real concurrency: opencode issues
tool calls in parallel and spawns subagent conversations, so the arrival
order of requests varies between runs even when nothing is wrong, and
only byte-identical bodies (retries, repeated calls) need the recorded
order, which the per-hash queue gives them. A miss is answered with HTTP
422, which the harness's client does not retry, so a diverged run dies
in seconds rather than resending the request on back-off until the trial
times out. Every recording is replayed once to completion as a canary
before it is used; a run passes when it finishes with every queue empty
and the same verifier reward, and every run that has passed the canary
has reproduced its recorded reward exactly.

\paragraph{Normalization rules.}
Fuzzy matching is excluded by design, because serving a recorded
response against a silently different state would corrupt a branch
instead of rejecting it. The only looseness is an explicit, named rule
applied at canonicalization time (the stored bodies are never rewritten,
so adding a rule needs no re-recording), and the test for admitting one
is provenance, not shape: a rule may match only bytes the harness injects
that provably cannot carry task state. Table~\ref{tab:normalize} lists
the rules in use. Blanket patterns such as ``any date-shaped string'' are
refused, since the tool outputs of a data-analysis agent are full of
timestamps that are data. The one structural rule sorts the lines of a
tool result that consists purely of absolute paths: opencode's
\texttt{glob} tool orders matches by file modification time, and files
copied into a fresh container carry that container's copy time, so the
order of a listing is per-container noise while the set is not.

\begin{table}[htbp]
\centering
\small
\caption{Normalization rules applied when hashing a request. Each matches text the harness injects; none touches content produced by the task environment or the model.}
\label{tab:normalize}
\begin{tabularx}{\linewidth}{l>{\raggedright\arraybackslash}X>{\raggedright\arraybackslash}X}
\toprule
rule & matches & why it is volatile \\
\midrule
\texttt{opencode-date} & the \texttt{Today's date:} line of the system prompt & stamped at session start \\
\texttt{opencode-tool-output-id} & \texttt{tool-output/tool\_<id>} spill paths in truncated-output notices & per-session id \\
\texttt{opencode-session-id} & the \texttt{task\_id: ses\_<id>} prefix on subagent results & per-session id \\
\texttt{python-object-address} & \texttt{<object at 0x...>} in printed Python reprs & allocator addresses \\
\texttt{sorted-path-listing} (structural) & a tool result that is a list of absolute paths & \texttt{glob} orders by modification time \\
\bottomrule
\end{tabularx}
\end{table}

\paragraph{Branch mode.}
To branch at cut $k$ the proxy is given the recording's conversation
root and the cut. It decides from the request body alone, by its depth
(the number of assistant messages), whether the request lies before,
at, or after the cut, so it keeps no per-client state and any number of
rollouts of one task share one proxy. Requests below the cut must hit
the recording, with non-consuming lookups so that every rollout reads
the same prefix; a miss there invalidates that rollout, and the runner
records it as an invalid prefix rather than a sample. The request at the
cut is checked against the recording as a fidelity test and then
forwarded live; deeper requests go live without lookup, and the live
traffic is itself recorded, so a rollout can later be replayed or
branched in turn. Two details protect $N$. The gateway in front of the
model serves identical requests from a response cache, and rollouts are
byte-identical up to the cut by construction, so the proxy marks every
forwarded request as non-cacheable; and the runner flags any rollout
whose first resampled step repeats another rollout's tool-call
identifiers as a duplicate sample, so a regression cannot silently count
one draw twice.

\paragraph{Deterministic environment.}
Most residual divergence came from the environment rather than the
harness, and three fixes at the source removed most of it. Python inside
the container runs with \texttt{PYTHONHASHSEED} pinned, so sets and
dictionaries iterate in the same order in every run and printed dumps of
them match. Trial retries are disabled, because a retried trial produces
a second recording of the same task and makes attribution by
conversation root ambiguous. And the agent class installs a
\texttt{ripgrep} wrapper that sorts results by path: opencode's
\texttt{glob} and \texttt{grep} tools cap their output at the first one
or two hundred matches ordered by modification time, so when a search
over a data lake exceeds the cap, two containers return different
\emph{sets}, which no rule may normalize; sorting at the source makes the
truncated window the same everywhere. With the stock agent and the
sorting rule alone, 75 of 135 LakeQA-mini recordings, 383 of 450 DABStep
and 354 of 400 SpreadsheetBench replayed to completion; with the
deterministic agent, 119, 431 and 343, and the object-address rule
lifted SpreadsheetBench to 363. These are the replay-clean counts of
Table~\ref{tab:dataset}.

\paragraph{Divergence classes that remain.}
What is left is environment-produced, and by policy it is never
normalized: a miss on one of these classes means the trajectory
consulted state that differs between containers, which is exactly what
the canary exists to find. Table~\ref{tab:divergence} lists the classes
by frequency in the remaining misses. Wall-clock time dominates: a
container cannot start at a chosen date, so \texttt{ls -l} listings of
directories created at start-up, the \texttt{time} builtin and
inspection of the trial's log directory all differ between recording
and replay (a preloaded fake-time library would clear the class and is
the one mitigation we have not applied). Filesystem-wide scans pick up
files written at run time, among them the session identifier as a file
name on disk, which no text rule can reach. Live network fetches,
the interleaving of stdout and stderr in multi-command shell calls, and
the chunk-timing-dependent window that the harness keeps when a tool
output exceeds its cap are the rest. Residual misses run at 0.5--0.9\%
of requests, one miss ending each affected run. For branching the rule
is simple: cuts are placed at or before the last verified hit of the
recording, and a trajectory whose recording does not replay to the cut
is not labelled there.

\begin{table}[htbp]
\centering
\small
\caption{Divergence classes remaining after the fixes above, from the replay canaries of the three benchmarks (counts are distinct misses in the final recordings; a miss ends its run). None is normalized.}
\label{tab:divergence}
\begin{tabularx}{\linewidth}{>{\raggedright\arraybackslash}Xl>{\raggedright\arraybackslash}X}
\toprule
class & source & status \\
\midrule
container wall clock: \texttt{ls -l} modification times, \texttt{time} output, trial log directory & environment & inherent; fake-time preload would remove it \\
filesystem-wide scans catching run-time files: package-manager caches, temporary libraries, the session file & environment & partly removable (disable the package manager's update check) \\
live network fetches: redirect tokens, search pages & environment & inherent \\
stdout/stderr interleaving in multi-command shell calls & environment & inherent \\
truncated-output window: which slice of an over-long tool output survives & harness, chunk timing & inherent \\
subagent results collapsing after an upstream miss & consequence of another miss & resolved with it \\
\bottomrule
\end{tabularx}
\end{table}

%% file: sections/appendix_rankmetrics.tex
\section{Rank correlation against noisy targets: detailed analysis}
\label{app:rankmetrics}

This appendix expands the argument of Section~\ref{sec:metrics} that rank
correlation over the steps of a trajectory, or over the candidate actions
at a state, cannot separate credit assigners when the target is estimated
from samples of an LLM policy. The first part derives the ceiling and
measures it on our ground truth and at the replay audit's budget; the
second measures the tie structure and reliability of QVal's released
labels.

\paragraph{What prior work measures.}
Table~\ref{tab:metrics} summarises the evaluation targets and metrics of
the benchmarks and audits closest to ours. They fall into two groups.
Benchmarks built on human or constructed labels score a discrete
decision: the first erroneous step (ProcessBench, AgentProcessBench),
the culprit step of a failure (Who\&When), or which of two candidate
steps is better (ToolPRMBench, WebRewardBench). Their labels are
categorical by construction, so accuracy and F1 are natural and the
chance level is known. The two studies with executed ground truth, the
replay audit of \citet{zhang2026credit} and QVal~\citep{qval2026},
instead have a continuous target, an estimated advantage or a reference
Q-value, and both score a signal by \emph{rank correlation} with it: the
audit by the Spearman correlation between a judge's per-turn credit and
the replay advantage within each trajectory, QVal by the Spearman
correlation between a signal's score and the reference value pooled over
all its (state, action) pairs.

\input{sections/appendix_metrics_table}

\paragraph{Summary.}
On our own ground truth, two disjoint halves of the rollouts
rank the steps of a trajectory with a Spearman correlation of only
0.27--0.48 at our budget of 16 rollouts per cut, and 0.23--0.41 at the
replay audit's budget, which caps any predictor's attainable correlation
at about 0.6--0.8 and turns the audit's negative result into a low-power
comparison; the same halves agree on the sign of steps both find decisive
95--98\% of the time. On QVal's released labels, whose reference value is
the maximum return of a strong reference policy over 16 rollouts, the
four candidate actions at a TerminalBench state carry identical labels in
a quarter of the states and at most two distinct labels in four fifths,
and where they are not tied the order is largely noise: two different
reference policies, each labelling the same states from its own rollouts,
order the candidates with an average correlation of 0.33 and pick the
same best action in 28 of 60 states against 15 by chance. QVal's pooled
correlation over all state--action pairs does not show this because it is
carried by the spread between states: a predictor that gives every
candidate its state's mean label, ordering nothing within any state,
scores 0.88, twice the best method. Ties and noise are properties of any
sampled LLM policy, so the same holds for our data, and rank correlation
over steps or over alternatives at a state is not a metric we can use to
separate credit assigners.

\paragraph{The ceiling.}
On the trajectories we labelled most advantages are near zero
(Appendix~\ref{sec:samplesize}), and in the replay audit 69.5\% of turns
have an advantage of exactly zero at the achieved resolution. When most
true differences are smaller than the estimator's noise, the ground-truth
ordering of those pairs is decided by the noise, and no predictor can
reproduce it. The expected Spearman
correlation of even a perfect predictor is then bounded by the
reliability of the target: if two independent estimates of the target
correlate at $r_{hh}$, the correlation of any predictor with one of them
cannot exceed about $\sqrt{r_{hh}}$, and the ceiling for a full-sample
estimate follows from the Spearman--Brown relation. A method score has to
be read against that ceiling, and a comparison with a shuffled control
has power only if the ceiling is well above the control.

We can measure this because our ground truth is built from independent
rollouts. Drawing two disjoint samples from the rollouts of every cut
and comparing the two resulting labellings (Table~\ref{tab:reliability},
100 random splits per trajectory, over the cuts with sixteen valid
rollouts) gives the agreement of the ground truth with itself as a
function of budget. At the audit's budget, about three factual replays
against twelve alternative continuations per turn, the two samples rank
the steps of a trajectory with a Spearman correlation of 0.23--0.41
across the three benchmarks, and agree on the sign of a nonzero
advantage 69--74\% of the time against a chance level of 50\%. By
Spearman--Brown the full-sample reliability of such a ranking is about
0.4--0.6, so a Spearman correlation above roughly 0.6--0.8 is
unattainable by any predictor, and the audit's reported medians of 0.11
for the judge against a shuffle interval reaching 0.12 are a low-power
comparison rather than evidence that judges carry no causal signal. Even
at our full budget, eight rollouts against eight, the two samples agree
on the ranking at only 0.27--0.48. Yet on steps that both samples find
\emph{decisive}, the interval excluding zero in each, they agree on the
sign 95--98\% of the time from three-against-twelve upward. The
information is there; rank correlation over all steps does not read it.

\input{sections/appendix_reliability_table}

QVal's Q-alignment is exposed to the same effect in a different form,
and its released labels let us measure it directly
(Table~\ref{tab:qval}).\footnote{From the ground-truth files and
evaluation summaries in the QVal repository; the script that produces
every number is released with \bench.} Its reference value is the
\emph{maximum} discounted return over 16 continuations of a strong
reference policy, so with pass/fail tasks it is $\gamma^{t}$ for the
shortest successful continuation, or 0 if none succeeded. On
TerminalBench, the environment closest to ours, this label takes only 8
to 21 distinct values over the 100 evaluation points, and among the four
candidate actions at a state it is identical for all four in 25 of the
100 states and takes at most two values in 79; QVal's own ranking
evaluator drops the all-tied states. Where the labels are not tied, their
within-state order is largely noise. QVal labelled the TerminalBench
states with three different reference policies (Codex, DeepSeek and
Opus), each producing its own value for every candidate from its own 16
rollouts, so any two of them give two independent labellings of the same
states, and their agreement bounds how much of the ordering is signal
rather than sampling noise. For the 60 states untied under both Codex
and DeepSeek, the two labellings order the four candidates with an
average Spearman correlation of 0.33 and name the same best action in
28, against 15 by chance. This is the ceiling against which the
per-state ranking scores of 0.03--0.18 that QVal reports on TerminalBench
have to be read. The pooled Spearman that QVal reports for scalar signals
does not see this problem because it is dominated by the spread between
states: only 30\% of the label variance over the 400 candidates lies
within states, and a predictor that assigns every candidate its state's
mean label, ordering nothing within any state, scores a pooled Spearman
of 0.88, twice the 0.20--0.45 of direct prompting. The between-state
component is also the less reliable one under the max aggregate: the
three reference models agree on the 100 evaluation-point labels at
Spearman 0.46--0.67 when each takes the maximum of its 16 returns, and
at 0.82--0.84 when each takes the mean of the same returns. The
gridworld and UI environments, where the reference is a scripted optimal
policy, behave differently: within-state variance is 69--71\% of the
total, few states are tied, and ranking methods reach 0.7--0.9 on the
gridworld (0.30--0.38 on the UI environment).
The design works where an exact optimal value exists and degrades in the
one environment with an LLM agent and sampled rollouts, which is the
setting dense supervision is meant for.

\begin{table}[htbp]
\centering
\small
\caption{Tie structure of QVal's reference labels (maximum over rollouts, four candidate actions per state) and the consequences for its two metrics. ``State-only'' is the pooled Spearman of a predictor that gives every candidate its state's mean label, ordering nothing within a state. Reported scores are the ranges over QVal's evaluation backbones for direct prompting (pooled) and for its ranking method (per state, tied states dropped). TerminalBench uses the Codex reference; the other environments use scripted optimal policies.}
\label{tab:qval}
\begin{tabular}{lccccc}
\toprule
 & states & \shortstack{all four\\tied} & \shortstack{$\le 2$\\labels} & \shortstack{state-only\\predictor $\rho$} & \shortstack{reported $\rho$\\pooled / per state} \\
\midrule
TerminalBench & 100 & 25 & 79 & 0.88 & 0.20--0.45 / 0.03--0.18 \\
ALFWorld      & 100 & 24 & 56 & 0.87 & 0.54--0.67 / 0.46--0.54 \\
OpenApps      & 94  & 3  & 38 & 0.51 & 0.26--0.50 / 0.30--0.38 \\
FrozenLake    & 239 & 0  & 36 & 0.67 & 0.36--0.64 / 0.71--0.93 \\
\bottomrule
\end{tabular}
\end{table}

%% file: sections/appendix_metrics_table.tex
\begin{table}[htbp]
\centering
\footnotesize
\caption{Evaluation targets and metrics of step-level credit benchmarks and audits. ``Ceiling'' is whether the paper reports how well its ground truth agrees with itself.}
\label{tab:metrics}
\begin{tabularx}{\linewidth}{>{\raggedright\arraybackslash}p{2.7cm}>{\raggedright\arraybackslash}X>{\raggedright\arraybackslash}X>{\raggedright\arraybackslash}p{2.6cm}}
\toprule
 & ground truth & metric & ceiling \\
\midrule
ProcessBench~\citep{processbench2024} & human first-error step in math solutions & F1 of first-error identification & -- \\
Who\&When~\citep{zhang2025whowhen} & human decisive-error step (and agent) & step and agent accuracy & -- \\
AgentProcessBench~\citep{agentprocessbench2026} & two experts, ternary per step, with propagation & step accuracy, first-error accuracy & inter-annotator agreement \\
ToolPRMBench~\citep{toolprmbench2026} & gold step vs LLM-judged incorrect alternative & pairwise preference accuracy & -- \\
WebRewardBench~\citep{webshepherd2025} & checklist-annotated preference pairs & pairwise accuracy, MRR & -- \\
Replay audit~\citep{zhang2026credit} & executed replay advantage, ~3 factual and 4$\times$3 alternative rollouts per turn & within-trajectory Spearman vs.\ a shuffle control; sign accuracy on nonzero turns & bootstrap CI on the median only \\
QVal~\citep{qval2026} & max return of a strong reference policy over 16 rollouts, 4 candidate actions per state & Spearman pooled over (state, action) pairs; per-state Spearman for rankers & agreement across two reference models \\
\bench (this paper) & on-policy mean of $N$ continuations, $\Vk$ and $\Ak$ with intervals & decisive-step sign accuracy, point of commitment, value error; rank correlation against a split-half ceiling & split-half reliability (Table~\ref{tab:reliability}) \\
\bottomrule
\end{tabularx}
\end{table}

%% file: sections/appendix_reliability_table.tex
\begin{table}[htbp]
\centering
\caption{Agreement of the ground truth with itself under two disjoint samples of the rollouts of every cut, 100 random splits per trajectory, ranges over the three benchmarks. ``nonzero'' is the replay audit's pivotal construction (advantage nonzero in both samples); ``decisive'' requires the interval to exclude zero in both. The last column is the mean number of steps per trajectory decisive in both samples.}
\label{tab:reliability}
\small
\begin{tabular}{lcccc}
\toprule
\shortstack[l]{rollouts\\per sample} & \shortstack{Spearman of\\step ranking} & \shortstack{sign agreement,\\nonzero steps} & \shortstack{sign agreement,\\decisive steps} & \shortstack{decisive steps\\per trajectory} \\
\midrule
3 vs 3 & 0.21--0.24 & 0.66--0.68 & 0.83--0.91 & 0.13--0.37 \\
3 vs 12 & 0.23--0.41 & 0.69--0.74 & 0.95--0.97 & 0.15--0.38 \\
6 vs 6 & 0.27--0.40 & 0.70--0.75 & 0.95--0.97 & 0.13--0.36 \\
8 vs 8 & 0.27--0.48 & 0.69--0.76 & 0.98--0.98 & 0.17--0.41 \\
\bottomrule
\end{tabular}
\end{table}

%% file: sections/appendix_baselines.tex
\section{Baseline credit assigners in detail}
\label{app:baselines}

This appendix gives the full interface and design of the assigners
summarised in Section~\ref{sec:baselines}, and the prior evidence for
each published design. %

\paragraph{Interface.}
An assigner receives a trajectory and returns, for every step, 
up to three fields: a value $\hat V_k \in [0,1]$,
an advantage $\hat A_k \in [-1,1]$, and a ternary label in
$\{+1, 0, -1\}$. Judges differ in which fields they produce natively, so
fixed derivation rules complete the rest: an advantage from consecutive
values ($\hat A_k = \hat V_k - \hat V_{k-1}$, with $\hat V_0$ the judge's
own prior when it gives one); a label from the advantage with a dead zone
of 0.1; an advantage of $\pm 1$ from a label alone. The rules are the same for every
assigner, so the tracks compare judges rather than post-processing.
Track A scores value and advantage against $\Vk$ and $\Ak$; Track B
scores the label against AgentProcessBench's human labels.

\paragraph{Rendering.}
Every judge reads the same dataset-agnostic rendering: the task text, then
one \texttt{[Step $k$]} block per step with the user message that
preceded it (conversational data), the agent's reasoning, each
tool call with its arguments, and each result with its status. Long
results are truncated head and tail under a per-result cap that shrinks
until the whole rendering fits a budget of 160k characters, so no prompt
depends on the verbosity of the benchmark. In hindsight the rendering
ends with an outcome block. Prefix judges see the rendering cut at step
$k$.

\begin{table}[htbp]
\centering
\small
\renewcommand{\arraystretch}{1.15}
\caption{Baseline credit assigners in full. ``Native'' is what the judge outputs before the derivation rules; $T$ is the number of steps. Calls are LLM calls per trajectory.}
\label{tab:baselines-full}
\begin{tabularx}{\linewidth}{l>{\raggedright\arraybackslash}Xlc>{\raggedright\arraybackslash}p{3.1cm}}
\toprule
assigner & design & native & calls & source \\
\midrule
\multicolumn{5}{l}{\emph{floors, no model}} \\
outcome & $\hat V_k = R$, $\hat A_k = 0$; the prior when blind & $V$, $A$ & 0 & trajectory-level floor \\
prior & $\hat V_k$ = dataset success rate, $\hat A_k = 0$ & $V$, $A$ & 0 & \\
position & value ramps to $R$; error results $-$, others $+$ & $V$, $A$, label & 0 & heuristic \\
\midrule
\multicolumn{5}{l}{\emph{whole trajectory, one pass}} \\
single\_pass & per-step value and advantage with a one-line reason & $V$, $A$ & 1 & ours \\
ternary & $+1$/$0$/$-1$ per step, anti-hindsight rules, $-1$ propagates & label & 1 & AgentProcessBench scheme \\
tarl & $1$/$0$/$-1$ per turn, $-1$ marks the one primary deviation & label & 1 & TARL prompt, as frozen by the audit \\
checklist & subgoal checklist from the task, per-step item status & $V$ & 2 & Web-Shepherd design \\
\midrule
\multicolumn{5}{l}{\emph{prefix at a time}} \\
stepwise & $P(\text{success})$ after each prefix; advantage by difference & $V$ & $T{+}1$ & PRM style \\
counterfactual & name the likely alternative action, $P$ after actual and after it & $V$, $A$ & $T$ & ours, after C3 \\
\midrule
\multicolumn{5}{l}{\emph{single decisive step}} \\
whowhen\_aao & the one step responsible for the failure (or success) & pivot & 1 & Who\&When prompt \\
whowhen\_sbs & walk the prefixes, stop at the first decisive mistake & pivot & $\le T$ & Who\&When method \\
\midrule
ensemble & mean of single\_pass, ternary, stepwise, tarl, checklist & $V$, $A$ & $T{+}6$ & \\
group & single\_pass with $K$ other runs of the task and their rewards & $V$, $A$ & 1 & ours, after GRPO \\
\bottomrule
\end{tabularx}
\end{table}

\paragraph{The assigners.}
Table~\ref{tab:baselines-full} lists them by how they read the trajectory.
Three \emph{floors} use no model: the outcome-only assigner gives every
step the recorded reward, the credit a trajectory-level method assigns
uniformly to its steps (GRPO-family training assigns one number per
trajectory too, though a group-relative advantage rather than the raw
reward); the prior gives every step the dataset's success rate; the position heuristic
ramps the value linearly toward the outcome and penalises steps whose tool
results returned an error. 

Four judges read the \emph{whole trajectory in
one pass}. Our single-pass judge asks directly for the two quantities the
benchmark measures, a value and an advantage per step. The ternary judge
re-implements the AgentProcessBench labelling scheme: correct, neutral or
harmful per step, judged on the information available at that step, with
a harmful label propagating until the agent recovers. The TARL judge is
the published turn-level judge of TARL as the replay audit froze it, with
its domain text generalised: one step at most may be marked the primary
cause of a deviation. The checklist judge follows Web-Shepherd: it first
writes three to eight verifiable subgoals from the task text alone, then
records each subgoal's status after every step; the value is the fraction
satisfied. 

Two judges read \emph{one prefix at a time}. The stepwise
judge is a process reward model without training: shown the prefix
through step $k$, it estimates the probability of success, and the
advantage is the difference of consecutive estimates. The counterfactual
judge is the LLM analogue of a leave-one-out estimate: at each step it
names the most plausible alternative action, estimates the success
probability after the actual step and after the alternative, and reports
the difference. 

Two judges name a \emph{single decisive step}, following
Who\&When. The all-at-once port shows the whole trajectory and asks for the
step responsible for the failure, or, symmetrically, the step most
decisive for a success; the step-by-step port walks the prefixes and stops
at the first step the judge calls the decisive mistake. Both spread their
verdict into credits by a fixed rule: advantage $\mp 1$ at the pivot and 0
elsewhere, labels $+1$ before a failure's pivot and $-1$ from it on. In
the blind condition they must first guess the outcome. The ensemble
averages the values and advantages of five judges. The \emph{group}
judge is the single-pass judge shown, in addition, $K$ other runs of the
same task by the same policy with their rewards, the fresh cut-0
rollouts of Section~\ref{sec:benchmark} rendered compactly; it credits
the recorded run only. It is the input a GRPO-style trainer has at hand,
a group of rollouts with their outcomes, and it asks whether a judge can
use the contrast. Under hindsight the run whose reward differs most from
the recorded one is always among the $K$; blind, one run with the highest
and one with the lowest reward are, chosen without reference to the
recorded outcome so that the choice cannot leak it. $K{=}3$ unless
stated.

\paragraph{What is known about them.}
The published designs come with evidence, but against five different
targets, and no two of them have been compared on the same one. Who\&When
scores its strategies against human-annotated culprit steps in
multi-agent failures: with GPT-4o the step-by-step walk finds the
annotated step 25.5\% of the time with the answer given and 15.3\%
without, the all-at-once prompt 12.5\% and 13.5\%, against a random
baseline of 19.1\%, so at the step level only the incremental strategy
beats chance, and only with the answer in hand~\citep{zhang2025whowhen}.
The ternary scheme is AgentProcessBench's own annotation rubric; applied
by twenty LLMs with one fixed prompt it agrees with the human step labels
at 67--82\% and finds the first erroneous step 61--66\% of the time for
the best models, against an inter-annotator agreement of 89\%, and no
alternative prompting strategy was tried~\citep{agentprocessbench2026}.
TARL's turn-level judge was validated only downstream, as a reward that
raises the $\tau$-bench pass rate by about six points over GRPO, with the
per-turn form of the reward reported as unstable and the trajectory-level
form used instead~\citep{tarl2025}; the one external check is the replay
audit, where the same judge ranks ALFWorld turns at a Spearman correlation
of 0.11 and gets the sign of a nonzero advantage right 60\% of the
time~\citep{zhang2026credit}. Web-Shepherd's checklist design was
validated on preference pairs: with a checklist, GPT-4o-mini's mean
reciprocal rank on WebRewardBench rises from 47.6 to 66.1, and the
trained 8B model reaches 97.8 and adds 10.9 points of success as a
search verifier on WebArena-lite~\citep{webshepherd2025}; the prompting
form we use is the ablation's ``with checklist'' arm. Prefix-value
prompting has the most favourable evidence: QVal finds plain prompting
for a state-action value to be the best of 21 signal families under its
Q-alignment metric, with the reservations of Appendix~\ref{app:rankmetrics}
about that metric~\citep{qval2026}. The counterfactual judge has no prior
evidence as a prompt; its nearest relative, C3, is a learned critic. Two
of the sources do compare something: Who\&When compares its own three
strategies, and the audit compares the TARL judge with two
likelihood-based signals. Nothing in the literature places attribution
prompts, turn-level judges, checklists, prefix values and ternary labels
against one another on a common ground truth, which is what Section~\ref{sec:results} does.

\paragraph{Provenance.}
The Who\&When prompts are the authors' MIT-licensed originals with the
multi-agent fields removed, since our trajectories have one agent. The
TARL prompt is the text of the audit paper's appendix, itself TARL's
appendix~C adapted to ALFWorld, with the ALFWorld wording replaced by our
generic step rendering; the audit's judge is therefore in the benchmark
under the conditions it was originally evaluated in, and its ``pivotal''
turn is our decisive step. The AgentProcessBench rubric and the
Web-Shepherd prompts are not licensed for redistribution, so their schemes
are re-implemented in our words. Reference copies of the two ported
prompts and a provenance note ship with the code.

%% file: sections/appendix_results.tex
\section{Detailed results}
\label{app:results}

The full metric tables behind Section~\ref{sec:results}, the bootstrap
intervals of the outcome conditions and the judge-side reliability
table, followed by the analyses that the main text summarises: harm
detection as a precision-recall problem, what error-only metrics reward,
whether the metrics order the assigners the same way, the magnitude of
the advantage, the size of the group shown to the group judge, the two
judge models, and Track B.

\FloatBarrier
\subsection{Every metric, every assigner, both judge models}
\input{sections/results_tables}

\FloatBarrier
\subsection{The outcome conditions with intervals, and judge-side reliability}
\input{sections/results_tables_extra}

\FloatBarrier
\subsection{Filtering harmful steps}
\begin{figure}[htbp]
\centering
\includegraphics[width=\linewidth]{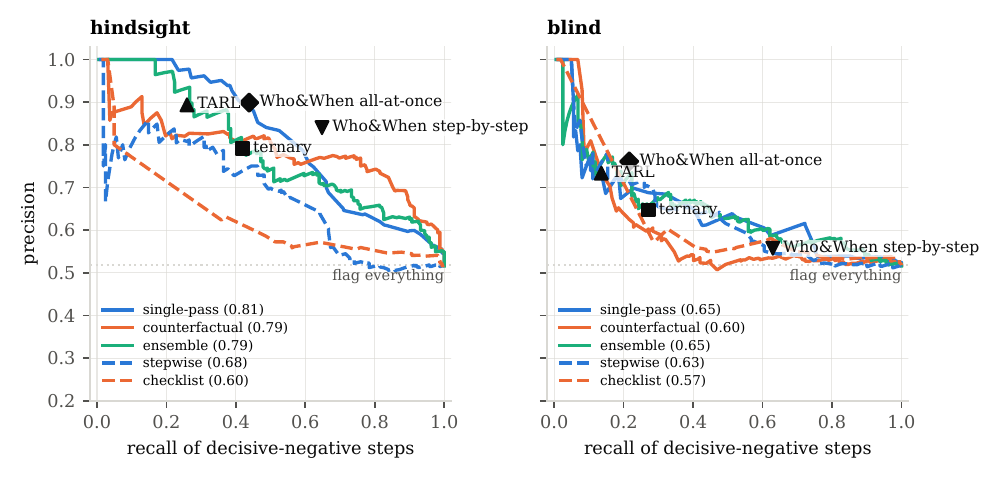}
\caption{Harm detection over decisive steps: positives are the decisive-negative steps, negatives the decisive-positive ones. Curves are the judges with graded credit, swept over every threshold on their predicted advantage, with the area in brackets; points are the label-only judges at their harmful label. The dotted line is the precision of flagging every decisive step. GPT-6 luna.}
\label{fig:harm}
\end{figure}

A pipeline that filters trajectories for supervised fine-tuning keeps or
drops a step, so it needs harmful steps flagged with high precision.
\emph{Harm detection} is scored over decisive steps only:
positives are the 162 decisive-negative steps, negatives the 151
decisive-positive ones, so a flag on a step whose advantage is not
decisive counts neither way. A judge with graded credit is swept over
every threshold on its predicted advantage, giving a precision-recall
curve, its area, and the operating point that maximises F1, which the
tables report; a label-only judge gives the single point of its harmful
label (Figure~\ref{fig:harm}). Under hindsight the graded judges separate
the two well: single-pass reaches an area of 0.81 under its
precision-recall curve, the ensemble and the counterfactual judge 0.79,
against 0.52 for flagging everything, and the label-only judges sit on
or inside those curves, the step-by-step Who\&When port at precision
0.84 and recall 0.65, TARL at 0.89 and 0.26. Blind, the areas fall to
0.57--0.65 and no label-only judge is better than the curve of a graded
one. The F1-maximising thresholds in the tables are near full recall for
most judges, because the positives are a majority of decisive steps;
the curves are the informative object.

\FloatBarrier
\subsection{Error-only metrics reward abstention}
The floors that never commit win the wrong-sign rate in both conditions
(and, in Appendix~\ref{sec:blind}, the position heuristic, whose value
ramps to the known outcome, wins the hindsight Brier score). Every error
metric in the tables is therefore
read beside its coverage or recall twin; a judge that is right on 96\% of
the 23\% of decisive steps it marks (all-at-once Who\&When) and one that
is right on 70\% of 83\% (the ensemble) serve different applications.

\FloatBarrier
\subsection{Do the metrics order the assigners the same way?}
The orderings agree in part. Under hindsight the Kendall correlation between the
orderings of the twelve assigners is 0.77 between affine MSE and point
of commitment and 0.46--0.52 between sign accuracy and each of those;
the harm-detection area, defined only for the five graded judges,
orders them exactly as point of commitment does and at 0.60 with the
other two. Blind the pattern is the
same with the ensemble on top of most orderings. So a general judge
exists for the hindsight applications, the single-pass or ensemble judge
is near the top of every ordering, but the value
target, which the blind applications need, selects differently
(Appendix~\ref{sec:blind}), and the
judges that are best at naming one culprit step are not the ones that
best rank steps by credit.

\FloatBarrier
\subsection{Advantage magnitude}
\label{app:magnitude}
\begin{figure}[htbp]
\centering
\includegraphics[width=\linewidth]{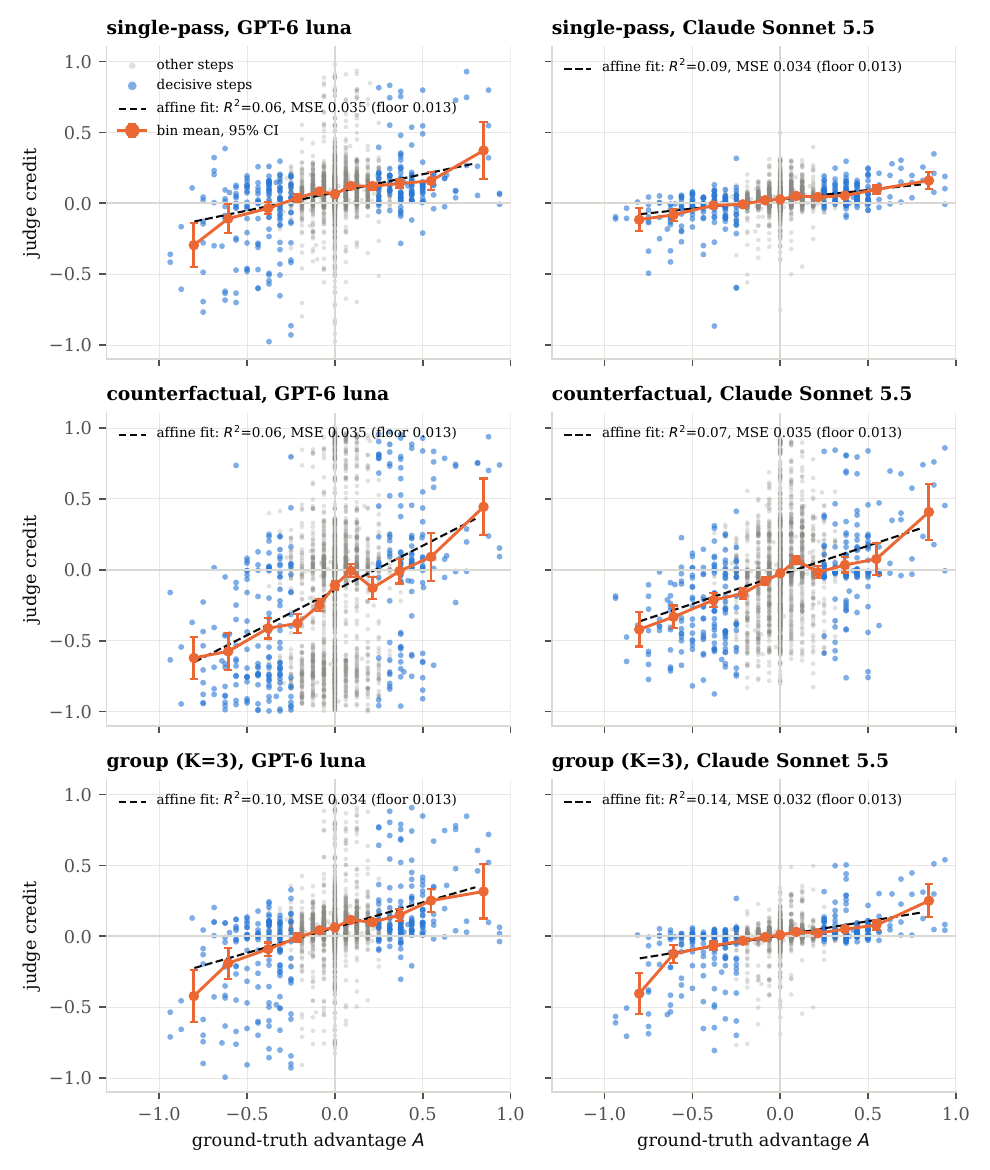}
\caption{The best cases for magnitude. The hindsight credit of the single-pass, counterfactual and group ($K{=}3$) judges, each on GPT-6 luna (left) and Claude Sonnet 5.5 (right), against the ground-truth advantage $A$ on all 2,586 labelled steps; decisive steps in blue. Orange: mean credit in fixed-width bins of the target with 95\% intervals; dashed: the affine fit, with its $R^2$ and the affine-fit MSE of the results tables (the target regressed on the credit, against the ground truth's noise floor). Credits are jittered by 0.012 so ties show.}
\label{fig:scatter}
\end{figure}

The affine-fit mean squared error of every assigner sits at the variance
of the advantage itself (0.037), 0.034--0.037 against a noise floor of 0.013,
and the best coefficient of determination of a single-trajectory judge
on GPT-6 luna is 0.064 (single-pass; 0.058 for the counterfactual judge). The judges know the sign of a minority of steps; they
do not know by how much a step moved the run's chances.
Figure~\ref{fig:scatter} shows the best cases under hindsight, three
judges by two models: the single-pass and counterfactual judges and the
group judge, each on GPT-6 luna and on Claude Sonnet 5.5. In every
panel the bin means rise monotonically from the harmful tail to the
helpful one, so each credit tracks the advantage in expectation, and
none has its scale. The single-pass judge compresses almost every step
into a band between 0 and $0.25$, so a step that cost the run half its
chances gets a mean credit of $-0.2$; the counterfactual judge uses the
whole range, but at every value of the advantage its credit spans $-1$
to $+1$, with a dense band of steps marked $-1$ running across all of
it. The higher $R^2$ values come from tightness rather than range: the
group judge keeps single-pass's compressed scale with less scatter
around the trend (0.10 on luna), and Sonnet compresses further still,
its single-pass credits almost all within $\pm 0.25$ and its bin means
running from $-0.1$ to $+0.15$ across the whole span of the advantage,
the picture of a judge that is careful rather than informed. The best
fit of all, the group judge on Sonnet at $R^2$ 0.14 and an affine MSE of
0.032 against a floor of 0.013, is the same picture with a sharper
harmful tail: the only steps it moves away from zero are the ones that
cost the run most.
For the RL application this means a
judge-derived surrogate advantage carries direction on the steps it is
confident about and noise elsewhere, and its scale is arbitrary.
Estimating the magnitude is the part of credit assignment with the most
room to improve, and the ground truth here is what lets a method claim
it has.

\FloatBarrier
\subsection{The group judge and the size of the group}
\label{app:group}
The group judge changes the picture more than any prompt design above.
Shown three other runs of the task with their rewards, the single-pass
prompt under hindsight locates the point of commitment in the top one
0.48 of the time (0.39 without the group; chance 0.15), reaches a
harm-detection area of 0.84 (0.81) and an $R^2$ of 0.10 (0.06), and
is right on 85\% of the decisive steps it credits confidently (77\%)
while covering half of them. Restricting
to the 435 tasks whose other runs do not all end alike, where there is a
contrast to show, gives the same numbers; blind, the group judge is the
best assigner on every metric but the wrong-sign rate (Appendix~\ref{sec:blind}). Varying
$K$ under hindsight, with the differences bootstrapped over paired
trajectories: one other run moves every point estimate in the right
direction (point of commitment 0.45) but establishes no difference from
the single-pass judge; three does, on accuracy over covered steps
($+0.09$, interval $[0.04, 0.15]$), point of commitment ($+0.09$,
$[0.02, 0.16]$), harm area, $R^2$ and wrong-sign rate, and it
also beats one run on accuracy over covered steps and wrong-sign
rate; eight differs from three on nothing, with point estimates
slightly below it, at twice the prompt (6.9k, 11.2k and 21.6k tokens on
average). Overall sign accuracy, where an abstention counts as wrong,
does not move with $K$ at all, because the group judge trades coverage
for accuracy. A GRPO group of a handful of rollouts is therefore the
right input, and the marginal rollout beyond three buys nothing. It
costs \$0.002 per trajectory on GPT-6 luna. On Claude Sonnet 5.5 the
group judge is the most accurate assigner in the benchmark on the
steps it credits, 99\% on the 26\% of decisive steps it commits to,
with a wrong-sign rate of 0.003, the best magnitude fit ($R^2$ 0.14,
Figure~\ref{fig:scatter}) and a point-of-commitment top-1 of 0.44, at
\$0.03 per trajectory.

\FloatBarrier
\subsection{The two judge models}
\label{app:models}
The same assigners were run with Claude Sonnet 5.5
(Figure~\ref{fig:hindsight}; tables above). The stronger model does not attribute better in
the sense that matters most: decisive sign accuracy, where an abstention
counts as wrong, falls for the three graded judges under hindsight
(single-pass 0.68 to 0.62, counterfactual 0.74 to 0.65, stepwise 0.58
to 0.52), no single-trajectory judge's $R^2$ passes 0.09 in either condition, and the two
models order the judge designs alike (Kendall 0.89 on sign accuracy,
0.83 on point of commitment, 0.78 on $R^2$), so the prompt matters more
than the model running it. What changes is the operating point. Sonnet
commits on far fewer decisive steps, single-pass coverage drops from
0.56 to 0.24 and stepwise from 0.45 to 0.17, and is far more accurate on
those it commits to, 0.97 against 0.77 for single-pass with the
intervals apart; and the all-at-once Who\&When port reaches
0.48 on point of commitment, the best of any configuration, which the
group judge matches on GPT-6 luna at a seventh of the cost, and the
group judge on Sonnet itself is the most selective and best-fitting
configuration of all. This agrees with
ProVer's observation (Section~\ref{sec:related}) that its frontier
judge was best on no environment: a stronger model is more careful
about which steps it names, and better calibrated about how a run will
end, without knowing more about which steps decided it.

\FloatBarrier
\subsection{Track B: AgentProcessBench}
\label{app:trackb}
The same twelve assigners, unchanged, were run on AgentProcessBench's
1,000 trajectories and scored against its 8,509 human step labels with
its own metrics (Table~\ref{tab:apb-azure_gpt-6-luna}). The all-at-once
Who\&When port is the best assigner on both metrics in both conditions:
hindsight step accuracy 0.78 and first-error accuracy 0.63, blind 0.75
and 0.54. For calibration, AgentProcessBench reports 0.70 and 0.58 for
GPT-5.2 with its own rubric, which we reproduced from its released
outputs with its script; our port of that rubric (the ternary judge) with
the far cheaper GPT-6 luna reaches 0.72 and 0.48. Step accuracy depends
on the projection: human labels are 63\% $+1$, so a judge whose native
label is the sign of a small advantage, mostly 0, scores 0.37 natively
and 0.70 once anything not judged harmful is projected to $+1$;
first-error accuracy is unaffected by the projection and is the number
we compare across tracks.

\paragraph{Do the two kinds of label rank the assigners the same way?}
In part, and the part is informative (Figure~\ref{fig:tracks}). Under hindsight, Track B's
first-error accuracy orders the twelve assigners like Track A's
attribution metrics: Kendall correlation 0.58 with point-of-commitment
top-1, 0.56 with affine MSE and 0.80 with the harm-detection area over
the five graded judges. It does not order them
like Track A's decisive-step sign accuracy (0.06), and neither Track B
metric does (-0.06 to 0.12). The two kinds of label agree on which
judges find the step that lost a run and disagree on which judges get the
sign of a step's credit right. The two largest disagreements are the
judges whose designs commit to one of the two questions. The
counterfactual judge has the best sign accuracy under causal labels and
is near the bottom under human labels (first-error 0.39, step accuracy
0.56): a judge that imagines an alternative and compares outcomes is
answering a causal question that the human annotators were not asked.
The step-by-step Who\&When port is the reverse, second under human
first-error (0.53) and at chance on the causal point of commitment
(0.15): the first step a reader would call a mistake is often not the
step after which the policy's chances fell, because the policy recovers
from most mistakes. Blind, the agreement weakens (0.23--0.40 for the
attribution metrics) as both tracks lose signal. For a practitioner the
conclusion is that a human-labelled set like AgentProcessBench is a fair
proxy for choosing a culprit-finding judge and an unreliable one for
choosing a credit signal for training, which is where the sign of every
step matters.

\input{sections/results_tables_apb}

%% file: sections/results_tables.tex
\begin{table}[t]
\centering
\footnotesize
\setlength{\tabcolsep}{3.5pt}
\caption{Judge Claude Sonnet 5.5, hindsight condition, 980 trajectories, 313 decisive steps, 193 points of commitment. Affine MSE of the advantage (noise floor 0.013); sign accuracy on decisive steps (majority-sign chance 0.52), the share of decisive steps the judge credited with a confident sign and its accuracy there; wrong-sign rate; point of commitment in the top 1 (chance 0.15) and top 3; harm detection over decisive steps: precision and recall at the F1-maximising threshold and the area under the precision-recall curve (flagging everything scores 0.52; label-only judges have a single point and no area). Judge cost is in the text.}
\label{tab:results-aws_claude-sonnet-5-5-hindsight}
\begin{tabular}{lcccccccccc}
\toprule
assigner & MSE & sign & cov. & sign$|$cov. & wrong & PoC@1 & PoC@3 & harm P & harm R & harm AUPRC \\
\midrule
outcome & 0.037 & 0.00 & 0.00 & -- & 0.00 & 0.08 & 0.44 & -- & 0.00 & -- \\
prior & 0.037 & 0.00 & 0.00 & -- & 0.00 & 0.08 & 0.44 & -- & 0.00 & -- \\
position & 0.037 & 0.48 & 0.00 & -- & 0.00 & 0.05 & 0.36 & -- & 0.00 & -- \\
single\_pass & 0.034 & 0.62 & 0.24 & 0.97 & 0.01 & 0.44 & 0.75 & 0.66 & 0.94 & 0.83 \\
ternary & 0.035 & 0.60 & 0.76 & 0.78 & 0.17 & 0.25 & 0.69 & 0.95 & 0.46 & -- \\
tarl & 0.035 & 0.15 & 0.15 & 0.98 & 0.00 & 0.27 & 0.58 & 0.98 & 0.29 & -- \\
checklist & 0.037 & 0.43 & 0.62 & 0.57 & 0.27 & 0.23 & 0.52 & 0.53 & 0.99 & 0.62 \\
stepwise & 0.037 & 0.52 & 0.17 & 0.65 & 0.06 & 0.16 & 0.52 & 0.68 & 0.08 & -- \\
counterfactual & 0.035 & 0.65 & 0.65 & 0.81 & 0.12 & 0.25 & 0.58 & 0.82 & 0.74 & 0.78 \\
whowhen\_aao & 0.034 & 0.33 & 0.33 & 0.98 & 0.01 & 0.48 & 0.66 & 0.95 & 0.44 & -- \\
whowhen\_sbs & 0.036 & 0.12 & 0.14 & 0.84 & 0.02 & 0.22 & 0.53 & 0.85 & 0.53 & -- \\
ensemble & 0.035 & 0.71 & 0.77 & 0.78 & 0.17 & 0.39 & 0.68 & 0.66 & 0.87 & 0.86 \\
group ($K{=}3$) & 0.032 & 0.59 & 0.26 & 0.99 & 0.00 & 0.44 & 0.76 & 0.68 & 0.94 & 0.85 \\
\bottomrule
\end{tabular}
\end{table}

\begin{table}[t]
\centering
\footnotesize
\setlength{\tabcolsep}{3.5pt}
\caption{Judge GPT-6 luna, hindsight condition, 980 trajectories, 313 decisive steps, 193 points of commitment. Affine MSE of the advantage (noise floor 0.013); sign accuracy on decisive steps (majority-sign chance 0.52), the share of decisive steps the judge credited with a confident sign and its accuracy there; wrong-sign rate; point of commitment in the top 1 (chance 0.15) and top 3; harm detection over decisive steps: precision and recall at the F1-maximising threshold and the area under the precision-recall curve (flagging everything scores 0.52; label-only judges have a single point and no area). Judge cost is in the text.}
\label{tab:results-azure_gpt-6-luna-hindsight}
\begin{tabular}{lcccccccccc}
\toprule
assigner & MSE & sign & cov. & sign$|$cov. & wrong & PoC@1 & PoC@3 & harm P & harm R & harm AUPRC \\
\midrule
outcome & 0.037 & 0.00 & 0.00 & -- & 0.00 & 0.08 & 0.44 & -- & 0.00 & -- \\
prior & 0.037 & 0.00 & 0.00 & -- & 0.00 & 0.08 & 0.44 & -- & 0.00 & -- \\
position & 0.037 & 0.48 & 0.00 & -- & 0.00 & 0.05 & 0.36 & -- & 0.00 & -- \\
single\_pass & 0.035 & 0.68 & 0.56 & 0.77 & 0.13 & 0.39 & 0.70 & 0.60 & 0.91 & 0.81 \\
ternary & 0.036 & 0.58 & 0.86 & 0.68 & 0.28 & 0.24 & 0.59 & 0.79 & 0.42 & -- \\
tarl & 0.036 & 0.13 & 0.15 & 0.89 & 0.02 & 0.25 & 0.56 & 0.89 & 0.26 & -- \\
checklist & 0.037 & 0.40 & 0.58 & 0.55 & 0.27 & 0.21 & 0.51 & 0.54 & 0.98 & 0.60 \\
stepwise & 0.037 & 0.58 & 0.45 & 0.63 & 0.17 & 0.21 & 0.59 & 0.52 & 1.00 & 0.68 \\
counterfactual & 0.035 & 0.74 & 0.73 & 0.79 & 0.15 & 0.21 & 0.58 & 0.69 & 0.89 & 0.79 \\
whowhen\_aao & 0.035 & 0.22 & 0.23 & 0.96 & 0.01 & 0.32 & 0.52 & 0.90 & 0.44 & -- \\
whowhen\_sbs & 0.037 & 0.08 & 0.10 & 0.84 & 0.02 & 0.15 & 0.45 & 0.84 & 0.65 & -- \\
ensemble & 0.036 & 0.64 & 0.83 & 0.70 & 0.25 & 0.37 & 0.64 & 0.62 & 0.93 & 0.79 \\
group ($K{=}3$) & 0.034 & 0.69 & 0.50 & 0.85 & 0.07 & 0.48 & 0.72 & 0.62 & 0.96 & 0.84 \\
\bottomrule
\end{tabular}
\end{table}

%% file: sections/results_tables_extra.tex
\begin{table}[t]
\centering
\footnotesize
\setlength{\tabcolsep}{4pt}
\caption{The outcome, read back. Sign accuracy on the decisive steps a judge credits with a confident sign, and point of commitment in the top one, when the judge is shown the true outcome (hindsight), the opposite outcome (flipped; reference answer and agent error hidden) and no outcome (blind). GPT-6 luna, 980 trajectories; 95\% paired-bootstrap intervals over trajectories in brackets.}
\label{tab:flipped}
\begin{tabular}{lcccccc}
\toprule
 & \multicolumn{3}{c}{sign accuracy on covered decisive steps} & \multicolumn{3}{c}{point of commitment, top 1} \\
\cmidrule(lr){2-4}\cmidrule(lr){5-7}
assigner & hindsight & flipped & blind & hindsight & flipped & blind \\
\midrule
single\_pass & 0.77 {\scriptsize[0.71,0.82]} & 0.25 {\scriptsize[0.19,0.32]} & 0.65 {\scriptsize[0.58,0.71]} & 0.39 {\scriptsize[0.32,0.46]} & 0.15 {\scriptsize[0.10,0.20]} & 0.29 {\scriptsize[0.23,0.35]} \\
ternary & 0.68 {\scriptsize[0.63,0.72]} & 0.41 {\scriptsize[0.36,0.47]} & 0.57 {\scriptsize[0.52,0.63]} & 0.24 {\scriptsize[0.18,0.32]} & 0.17 {\scriptsize[0.11,0.23]} & 0.21 {\scriptsize[0.16,0.27]} \\
tarl & 0.89 {\scriptsize[0.79,0.98]} & 0.30 {\scriptsize[0.19,0.46]} & 0.73 {\scriptsize[0.57,0.92]} & 0.25 {\scriptsize[0.20,0.32]} & 0.15 {\scriptsize[0.10,0.21]} & 0.17 {\scriptsize[0.12,0.24]} \\
checklist & 0.55 {\scriptsize[0.48,0.62]} & 0.46 {\scriptsize[0.39,0.53]} & 0.51 {\scriptsize[0.45,0.59]} & 0.21 {\scriptsize[0.14,0.28]} & 0.15 {\scriptsize[0.10,0.21]} & 0.18 {\scriptsize[0.13,0.24]} \\
whowhen\_aao & 0.96 {\scriptsize[0.91,1.00]} & 0.05 {\scriptsize[0.01,0.09]} & 0.66 {\scriptsize[0.57,0.76]} & 0.32 {\scriptsize[0.27,0.40]} & 0.08 {\scriptsize[0.05,0.13]} & 0.28 {\scriptsize[0.23,0.34]} \\
whowhen\_sbs & 0.84 {\scriptsize[0.68,0.97]} & 0.28 {\scriptsize[0.14,0.42]} & 0.49 {\scriptsize[0.36,0.63]} & 0.15 {\scriptsize[0.10,0.21]} & 0.09 {\scriptsize[0.05,0.13]} & 0.14 {\scriptsize[0.09,0.19]} \\
counterfactual & 0.79 {\scriptsize[0.75,0.84]} & 0.27 {\scriptsize[0.23,0.32]} & 0.54 {\scriptsize[0.48,0.59]} & 0.21 {\scriptsize[0.16,0.27]} & 0.10 {\scriptsize[0.06,0.15]} & 0.20 {\scriptsize[0.16,0.26]} \\
stepwise & 0.63 {\scriptsize[0.54,0.71]} & 0.46 {\scriptsize[0.38,0.55]} & 0.58 {\scriptsize[0.48,0.66]} & 0.21 {\scriptsize[0.16,0.27]} & 0.17 {\scriptsize[0.12,0.23]} & 0.20 {\scriptsize[0.15,0.27]} \\
ensemble & 0.70 {\scriptsize[0.65,0.75]} & 0.41 {\scriptsize[0.35,0.48]} & 0.58 {\scriptsize[0.53,0.64]} & 0.37 {\scriptsize[0.30,0.44]} & 0.14 {\scriptsize[0.09,0.19]} & 0.32 {\scriptsize[0.26,0.39]} \\
\bottomrule
\end{tabular}
\end{table}

\begin{table}[t]
\centering
\small
\caption{Judge-side reliability: two independent runs of each judge (fresh samples at the model's default temperature). Sign agreement on decisive steps that both runs credit confidently, $R^2$ between the two runs' advantages over all labelled steps, and the share of trajectories where both runs rank the same step first. GPT-6 luna, hindsight.}
\label{tab:judgenoise}
\begin{tabular}{lcccc}
\toprule
assigner & both confident & sign agreement & advantage $R^2$ & same top step \\
\midrule
single\_pass & 134 & 0.97 & 0.56 & 0.61 \\
ternary & 263 & 0.93 & 0.67 & 0.87 \\
tarl & 42 & 1.00 & 0.68 & 0.93 \\
checklist & 144 & 0.98 & 0.52 & 0.43 \\
whowhen\_aao & 67 & 1.00 & 0.67 & 0.85 \\
whowhen\_sbs & 16 & 1.00 & 0.27 & 0.79 \\
counterfactual & 207 & 1.00 & 0.74 & 0.46 \\
stepwise & 100 & 0.87 & 0.41 & 0.45 \\
ensemble & 249 & 0.96 & 0.78 & 0.68 \\
\bottomrule
\end{tabular}
\end{table}

%% file: sections/results_tables_apb.tex
\begin{table}[t]
\centering
\small
\caption{Track B: judge GPT-6 luna on AgentProcessBench's 1,000 trajectories and 8,509 human step labels. Step accuracy under the native ternary projection (the assigner's own label) and the harm projection ($+1$ unless the step is judged harmful); first-error accuracy is projection-insensitive. Chance: labelling every step $+1$ gives step accuracy 0.63, and a judge that never flags a step matches the first-error index on the 39\% of trajectories that have none.}
\label{tab:apb-azure_gpt-6-luna}
\setlength{\tabcolsep}{5pt}
\begin{tabular}{lcccccc}
\toprule
 & \multicolumn{3}{c}{hindsight} & \multicolumn{3}{c}{blind} \\
\cmidrule(lr){2-4}\cmidrule(lr){5-7}
assigner & \shortstack{step acc\\native} & \shortstack{step acc\\harm} & \shortstack{first\\error} & \shortstack{step acc\\native} & \shortstack{step acc\\harm} & \shortstack{first\\error} \\
\midrule
outcome & 0.05 & 0.63 & 0.39 & 0.05 & 0.63 & 0.39 \\
prior & 0.05 & 0.63 & 0.39 & 0.05 & 0.63 & 0.39 \\
position & 0.38 & 0.63 & 0.39 & 0.38 & 0.63 & 0.39 \\
single\_pass & 0.37 & 0.70 & 0.52 & 0.32 & 0.68 & 0.53 \\
ternary & 0.67 & 0.72 & 0.48 & 0.65 & 0.71 & 0.48 \\
tarl & 0.70 & 0.73 & 0.51 & 0.68 & 0.71 & 0.52 \\
checklist & 0.29 & 0.64 & 0.39 & 0.28 & 0.63 & 0.39 \\
stepwise & 0.32 & 0.47 & 0.32 & 0.34 & 0.54 & 0.38 \\
counterfactual & 0.42 & 0.56 & 0.39 & 0.35 & 0.43 & 0.30 \\
whowhen\_aao & 0.78 & 0.78 & 0.63 & 0.75 & 0.75 & 0.54 \\
whowhen\_sbs & 0.69 & 0.69 & 0.53 & 0.44 & 0.51 & 0.38 \\
ensemble & 0.65 & 0.70 & 0.50 & 0.65 & 0.70 & 0.51 \\
\bottomrule
\end{tabular}
\end{table}

%% file: sections/blind.tex
\section{Judges without the outcome}
\label{sec:blind}

Two applications of a credit assigner run before the outcome
exists: picking the next action among samples, and deciding whether a
run is worth continuing. They need a judge that works \emph{blind}, from
the trajectory alone, and the blind condition of the benchmark is their
evaluation. Tables~\ref{tab:results-azure_gpt-6-luna-blind}
and~\ref{tab:results-aws_claude-sonnet-5-5-blind} score every assigner
blind with the two judge models. The findings, in short: most of the
hindsight accuracy of Section~\ref{sec:results} does not survive the
loss of the outcome; no single-trajectory judge's blind value beats a
constant, so none serves budget control; test-time selection does work, but
through a different kind of judge, one that compares the candidates
side by side rather than scoring the sampled step; and showing a judge
other runs of the task with their rewards is the one thing that gives
a step scorer real blind signal.

\FloatBarrier
\paragraph{Metrics.}
Two metrics belong to this section.
\emph{Selection gain}: the mean reward of the continuation whose first
action the judge picked, minus that of a random pick and minus that of
the recorded action. \emph{Brier above floor}: the Brier score of
$\hat V_k$ minus the $\Vk(1-\Vk)/N$ that estimation noise contributes,
with a five-bin calibration error; a stopping rule thresholds this
value, so its calibration is what matters. The blind tables also carry the hindsight metrics,
so that the two conditions can be read side by side.

\FloatBarrier
\paragraph{Measuring selection without extra rollouts.}
Every continuation from cut $k{-}1$ begins with a sampled action and
ends in a verifier reward, and Appendix~\ref{sec:resample} shows that the
$N$ first actions at a cut are diverse. A judge shown the state and those
$N$ first actions, blind to their outcomes, and asked to pick one is a
best-of-$N$ selector, and the reward of the continuation it picked is an
unbiased sample of the value of its choice. Averaged over cuts this gives
the selection gain over a random pick and over the recorded action with
no additional rollouts. We do not report regret against the best
alternative: most alternatives are sampled once, and the maximum of
one-sample value estimates is biased upward by an amount that depends on
$N$, so the ``best'' alternative is partly an artefact of the sampling.

\input{sections/results_tables_blind}

\FloatBarrier
\paragraph{Most of the hindsight accuracy vanishes.}
Without the outcome, sign accuracy on covered decisive steps falls to
0.49--0.73 for every judge, the highest being TARL on the 10\% of
decisive steps it marks. The counterfactual judge is the clearest
case: blind it commits to 85\% of decisive steps and is right on 54\% of
them, so its hindsight accuracy came from reading the outcome back into
the steps, not from reasoning about alternatives. The ensemble and the
single-pass judge keep a modest edge on the point of commitment (0.32 and
0.29 in the top one) and the ensemble on sign accuracy (0.58 on 86\%
coverage).

\FloatBarrier
\paragraph{Single-trajectory values are worse than a constant.}
The Brier score of the predicted value is the metric for budget control,
and no judge that sees one trajectory produces a value usable as a
stopping signal in either condition. Blind, every such judge is worse
than a constant: the dataset success rate
scores 0.167 above the noise floor, the judges 0.172--0.239, with three
times the prior's calibration error. Under hindsight the best value
predictor uses no model: the position floor, which ramps the value from
the prior to the recorded reward along the trajectory, scores 0.067,
better than every judge (0.085 for the counterfactual judge,
0.100--0.107 for the ensemble, stepwise and single-pass judges), and the
bare outcome floor (0.090) beats four of the five; a judge's predicted value
carries nothing beyond the recorded outcome and the step index, and the
value metric orders the assigners unlike every other hindsight metric
(Kendall $-0.23$ to 0.20 with the rest). Half of the labelled steps have
a value of exactly 0 or 1, so this is the easy half of the problem, the
saturated trajectories where ramping to the outcome is close to the
truth by construction; the judges lose there too. The group judge is
the exception, above; even there, a ramp from the task's success rate
$V_0$ to the recorded reward scores 0.030 under hindsight, below the
Sonnet group judge's 0.045, so with the outcome known the best value
estimate is still model-free.

\FloatBarrier
\paragraph{A judge that sees the group.}
The group judge of Section~\ref{sec:baselines}, shown three other runs
of the task with their rewards, is the best blind assigner on every
metric but the wrong-sign rate, which rewards abstention: sign accuracy
0.65 against 0.55 for single-pass and 0.57 for the
ensemble, a harm-detection area of
0.75 against 0.65, and a value whose Brier score, 0.13 above the floor,
is the first blind one to beat the prior. The sibling rewards tell the
judge the task's success rate, and a judge that knows it should at
least predict it: a model-free predictor that gives every step the
task's fresh-rollout success rate $V_0$ scores 0.085 above the floor,
which the luna group judge, at 0.126, does not reach, so its value gain
is the task rate read imperfectly, and its sign and point-of-commitment
gains are about steps. The same judge on Claude Sonnet 5.5 is a
different object. Its blind value scores 0.050, well past the $V_0$
predictor, with an $R^2$ of 0.10; it commits on 20\% of decisive steps
and is right on 90\% of them, locates the point of commitment in the
top one 0.40 of the time, and has a harm-detection area of 0.78. It is
the first blind value estimate in the benchmark that could serve as a
stopping signal, at \$0.03 per trajectory. It is
blind to the recorded run's outcome but not to its siblings', which is
the information a GRPO-style trainer holds; for a single run with
nothing to compare against, no step scorer has blind signal.

\FloatBarrier
\paragraph{A stronger judge, blind.}
With Claude Sonnet 5.5 the pattern of Section~\ref{sec:results} is
sharper: its single-pass judge covers 12\% of decisive steps at 0.86
accuracy against luna's 48\% at 0.65, point of commitment barely moves,
and $R^2$ stays at or below 0.03. Its values are better calibrated
in both conditions, the Brier score above floor improving with
separated intervals for four of the five value-producing judges: under
hindsight three of them edge out the position ramp (stepwise and
counterfactual at 0.060, single-pass at 0.064, against 0.067), and
blind four of the five beat the prior, single-pass by the most at
0.123; given the group, the same model reaches 0.050,
as above.

\FloatBarrier
\paragraph{Selection: picking the next action blind.}
Table~\ref{tab:selection} reports the one application that the judges
can serve only blind. Shown the prefix and the distinct first actions of
the 16 continuations at a cut, the single-pass judge's pick is worth more
than a random pick by 0.024 on DABStep, 0.009 on LakeQA and 0.019 on
SpreadsheetBench (3.0, 1.2 and 2.5 standard errors), and more than the
policy's own recorded action by 0.011--0.036. The policy's mode, the
action it sampled most often, is worth no more than a random pick. The
gains are real and small: a judge choosing among a frontier policy's own
samples adds one or two points of success probability per decision,
which compounds over a run but is far from the gap between $V_k$ and 1.
The judge picks the mode in 7--29\% of cuts and the recorded action in
1--22\%, so its preferences are not the policy's. A system that pays
per call would not invoke the selector at every step; the blind
judgements of the recorded action, which exist for every step, let us
score a two-stage policy that keeps the sampled action when the
single-pass judge's blind advantage clears a threshold and calls the
selector otherwise. Calling the selector everywhere is worth 0.028 over
keeping the recorded action; the best threshold adds no more than 0.006
to that and sits at flagging 83--94\% of steps, so the gate buys
economy rather than accuracy: at a quarter of steps flagged it retains
about half of the gain (0.015) with the single-pass gate and 0.024 with
the group judge as gate. Discarding a flagged action and resampling
once without comparing, the same gates at the same rate gain 0.007 and
0.013, about half as much: the
value is in the comparison among alternatives, not in the verdict on
one.

\input{sections/results_tables_blind_extra}

%% file: sections/results_tables_blind.tex
\begin{table}[t]
\centering
\footnotesize
\setlength{\tabcolsep}{3.5pt}
\caption{Judge Claude Sonnet 5.5, blind condition, 980 trajectories, 313 decisive steps, 193 points of commitment. Affine MSE of the advantage (noise floor 0.013); sign accuracy on decisive steps (majority-sign chance 0.52), the share of decisive steps the judge credited with a confident sign and its accuracy there; wrong-sign rate; point of commitment in the top 1 (chance 0.15) and top 3; harm detection over decisive steps: precision and recall at the F1-maximising threshold and the area under the precision-recall curve (flagging everything scores 0.52; label-only judges have a single point and no area); Brier score of the value above its noise floor. Judge cost is in the text.}
\label{tab:results-aws_claude-sonnet-5-5-blind}
\begin{tabular}{lccccccccccc}
\toprule
assigner & MSE & sign & cov. & sign$|$cov. & wrong & PoC@1 & PoC@3 & harm P & harm R & harm AUPRC & Brier$-$floor \\
\midrule
outcome & 0.037 & 0.00 & 0.00 & -- & 0.00 & 0.08 & 0.44 & -- & 0.00 & -- & 0.167 \\
prior & 0.037 & 0.00 & 0.00 & -- & 0.00 & 0.08 & 0.44 & -- & 0.00 & -- & 0.167 \\
position & 0.037 & 0.48 & 0.00 & -- & 0.00 & 0.05 & 0.36 & -- & 0.00 & -- & 0.167 \\
single\_pass & 0.036 & 0.50 & 0.12 & 0.86 & 0.02 & 0.30 & 0.60 & 0.55 & 0.95 & 0.67 & 0.123 \\
ternary & 0.037 & 0.47 & 0.72 & 0.65 & 0.25 & 0.20 & 0.63 & 0.76 & 0.36 & -- & -- \\
tarl & 0.037 & 0.12 & 0.18 & 0.67 & 0.06 & 0.24 & 0.51 & 0.67 & 0.23 & -- & -- \\
checklist & 0.037 & 0.40 & 0.62 & 0.52 & 0.30 & 0.19 & 0.47 & 0.52 & 0.99 & 0.56 & 0.247 \\
stepwise & 0.037 & 0.50 & 0.37 & 0.65 & 0.13 & 0.26 & 0.52 & 0.69 & 0.30 & -- & 0.132 \\
counterfactual & 0.037 & 0.52 & 0.51 & 0.58 & 0.21 & 0.22 & 0.52 & 0.54 & 0.98 & 0.60 & 0.159 \\
whowhen\_aao & 0.037 & 0.23 & 0.34 & 0.68 & 0.11 & 0.35 & 0.52 & 0.69 & 0.33 & -- & -- \\
whowhen\_sbs & 0.037 & 0.12 & 0.19 & 0.66 & 0.06 & 0.22 & 0.48 & 0.63 & 0.45 & -- & -- \\
ensemble & 0.036 & 0.63 & 0.71 & 0.65 & 0.25 & 0.31 & 0.55 & 0.57 & 0.94 & 0.68 & 0.141 \\
group ($K{=}3$) & 0.034 & 0.54 & 0.20 & 0.90 & 0.02 & 0.40 & 0.70 & 0.65 & 0.91 & 0.78 & 0.050 \\
\bottomrule
\end{tabular}
\end{table}

\begin{table}[t]
\centering
\footnotesize
\setlength{\tabcolsep}{3.5pt}
\caption{Judge GPT-6 luna, blind condition, 980 trajectories, 313 decisive steps, 193 points of commitment. Affine MSE of the advantage (noise floor 0.013); sign accuracy on decisive steps (majority-sign chance 0.52), the share of decisive steps the judge credited with a confident sign and its accuracy there; wrong-sign rate; point of commitment in the top 1 (chance 0.15) and top 3; harm detection over decisive steps: precision and recall at the F1-maximising threshold and the area under the precision-recall curve (flagging everything scores 0.52; label-only judges have a single point and no area); Brier score of the value above its noise floor. Judge cost is in the text.}
\label{tab:results-azure_gpt-6-luna-blind}
\begin{tabular}{lccccccccccc}
\toprule
assigner & MSE & sign & cov. & sign$|$cov. & wrong & PoC@1 & PoC@3 & harm P & harm R & harm AUPRC & Brier$-$floor \\
\midrule
outcome & 0.037 & 0.00 & 0.00 & -- & 0.00 & 0.08 & 0.44 & -- & 0.00 & -- & 0.167 \\
prior & 0.037 & 0.00 & 0.00 & -- & 0.00 & 0.08 & 0.44 & -- & 0.00 & -- & 0.167 \\
position & 0.037 & 0.48 & 0.00 & -- & 0.00 & 0.05 & 0.36 & -- & 0.00 & -- & 0.167 \\
single\_pass & 0.037 & 0.55 & 0.48 & 0.65 & 0.17 & 0.29 & 0.58 & 0.53 & 0.98 & 0.65 & 0.202 \\
ternary & 0.037 & 0.50 & 0.88 & 0.57 & 0.37 & 0.21 & 0.52 & 0.65 & 0.27 & -- & -- \\
tarl & 0.037 & 0.07 & 0.10 & 0.73 & 0.03 & 0.17 & 0.49 & 0.73 & 0.14 & -- & -- \\
checklist & 0.037 & 0.38 & 0.60 & 0.51 & 0.29 & 0.18 & 0.48 & 0.53 & 0.99 & 0.57 & 0.239 \\
stepwise & 0.037 & 0.54 & 0.44 & 0.58 & 0.19 & 0.20 & 0.51 & 0.52 & 1.00 & 0.63 & 0.193 \\
counterfactual & 0.037 & 0.53 & 0.85 & 0.54 & 0.40 & 0.20 & 0.41 & 0.53 & 0.97 & 0.60 & 0.230 \\
whowhen\_aao & 0.037 & 0.18 & 0.27 & 0.66 & 0.09 & 0.28 & 0.47 & 0.76 & 0.22 & -- & -- \\
whowhen\_sbs & 0.037 & 0.10 & 0.19 & 0.49 & 0.10 & 0.14 & 0.39 & 0.56 & 0.63 & -- & -- \\
ensemble & 0.037 & 0.57 & 0.86 & 0.58 & 0.36 & 0.32 & 0.57 & 0.52 & 0.99 & 0.65 & 0.172 \\
group ($K{=}3$) & 0.035 & 0.65 & 0.48 & 0.73 & 0.13 & 0.36 & 0.62 & 0.56 & 0.96 & 0.75 & 0.126 \\
\bottomrule
\end{tabular}
\end{table}

%% file: sections/results_tables_blind_extra.tex
\begin{table}[t]
\centering
\small
\caption{Test-time selection, blind. At every labelled cut the judge (GPT-6 luna) is shown the prefix and the distinct first actions of the 16 continuations and picks one; the mean reward of the picked action's continuations estimates the value of the pick. Gains are differences of success probability, averaged over cuts, with standard errors; ``mode'' is the most frequently sampled action.}
\label{tab:selection}
\setlength{\tabcolsep}{4pt}
\begin{tabular}{lrrrrrr}
\toprule
 & cuts & \shortstack{cands.\\per cut} & \shortstack{judge\\$-$ random} & \shortstack{judge\\$-$ recorded} & \shortstack{mode\\$-$ random} & \shortstack{judge\\picks mode} \\
\midrule
DABStep & 1575 & 8.6 & $+0.024 \pm 0.008$ & $+0.036 \pm 0.010$ & $+0.001 \pm 0.005$ & 0.17 \\
LakeQA-mini & 853 & 9.4 & $+0.009 \pm 0.008$ & $+0.017 \pm 0.010$ & $-0.001 \pm 0.007$ & 0.29 \\
SpreadsheetBench & 1139 & 11.8 & $+0.019 \pm 0.008$ & $+0.011 \pm 0.012$ & $+0.005 \pm 0.007$ & 0.07 \\
\bottomrule
\end{tabular}
\end{table}

%% file: sections/cost.tex
\section{The cost of a step}
\label{sec:cost}

Success is not the only thing a step can waste. On a task the policy
solves on every attempt, no step can have a measurable success advantage,
yet a step that writes a buggy script the agent later repairs, or that
takes an unnecessary detour, is a bad step by any reasonable account. The
same continuations measure this at no extra cost, because every rollout
records its token usage.

\FloatBarrier
\paragraph{Unit.} Prices differ by provider and change monthly, and
input, cached input and output tokens are priced very differently, so we
express cost in \emph{input-token equivalents} (ITE): 1 per uncached
input token, 0.1 per cached input token, 5 per output token. The weights
follow the ratios of 2026 list prices (OpenAI's GPT-5.6 family charges
6$\times$ input for output and GPT-5 8$\times$; Anthropic's Claude 5 family
5$\times$; Gemini 3.x 4--8$\times$; cached input is 10\% of input at all
three) and their history (GPT-4 2$\times$, GPT-3.5 3$\times$, GPT-4o 4$\times$
with cached input at 50\%). Raw prompt, cached and completion token
counts are released alongside, so any other pricing can be applied.

\FloatBarrier
\paragraph{Quantities.} For each cut $k$ let $C_k$ be the expected total
ITE of the run when the policy continues from the state after step $k$,
$P_k$ the recorded cost of steps $1..k$ (identical for every rollout of
the cut, since the prefix is replayed), and $R_k = C_k - P_k$ the expected
\emph{remaining} cost after step $k$. The \emph{cost advantage} of step $k$,
\[
\Delta C_k \;=\; C_k - C_{k-1} \;=\; (c_k + R_k) - R_{k-1},
\]
is positive when taking step $k$ as recorded made the run dearer than
resampling it would have; $c_k$ is the step's own cost and the prefix
cancels. We report it with a confidence interval and a decisive flag, as
for the success advantage, and, as the number to read, \emph{relative} to
what the policy expected to spend from before the step,
$\Delta C_k / R_{k-1}$. The relative form matters because a fixed prefix
makes totals look stable: across the dataset, the median coefficient of
variation of total cost across a cut's rollouts is 0.10--0.14, against
0.17--0.43 for fresh rollouts. A step is \emph{substantial} when its cost advantage
is decisive and $|\Delta C_k / R_{k-1}| \geq 0.1$. A user who fixes an
exchange rate $\lambda$ between ITE and success obtains the utility
$U_k = \Vk - \lambda C_k$ and its advantage $\Ak - \lambda \Delta C_k$;
\bench reports $V$ and $C$ separately and leaves $\lambda$ to the user.

\FloatBarrier
\paragraph{On the dataset.} Of the 2,589 labelled steps
(Appendix~\ref{sec:samplesize}), 1,025 have a decisive cost advantage and
918 a substantial one, 641 of them at $|\Delta C_k / R_{k-1}| \geq 0.25$;
the 46 trajectories with $\Vk \in \{0,1\}$ everywhere contribute 110 of
the substantial steps. On one LakeQA task solved on every rollout, step 7
raised the expected remaining cost of the run by 194\%. The counts are
stable under the unit's weights: with the output multiplier at 2, 5 or 8
and cached input at 0.1, the substantial count moves by less than 3\%;
pricing cached input at 0.5 lowers it by 14\%, and raw token counts by
18\%.

\FloatBarrier
\paragraph{Metrics.} Against the cost target we score, on the steps
with a substantial cost advantage, the sign accuracy of the predicted
cost direction (a judge asked about waste gives it directly; for every
other judge the negated advantage stands in), its coverage, and the
precision and recall of flagged wasteful steps against the steps that
made the run dearer.

\FloatBarrier
\paragraph{The cost target is beyond the judges.}
Table~\ref{tab:cost} scores every judge against the 918 steps with a
substantial cost advantage, three times the number of decisive success
steps. A judge asked directly which steps wasted effort predicts the
sign of the cost effect on 49\% of them against a majority-sign chance
of 54\%, 56\% on the steps it commits to, with precision 0.27 and recall
0.30 at a base rate of 0.19; no other judge's negated advantage does
better, and the counterfactual judge's 59\% blind comes with the same
confidence on every step. The cost labels are the one population that is
dense on tasks the policy always solves, and the judges cannot read it:
whether a step made the rest of the run dearer is not visible in the
trajectory text the way a wrong answer is.

\input{sections/results_tables_cost}

\begin{figure}[htbp]
\centering
\includegraphics[width=\linewidth]{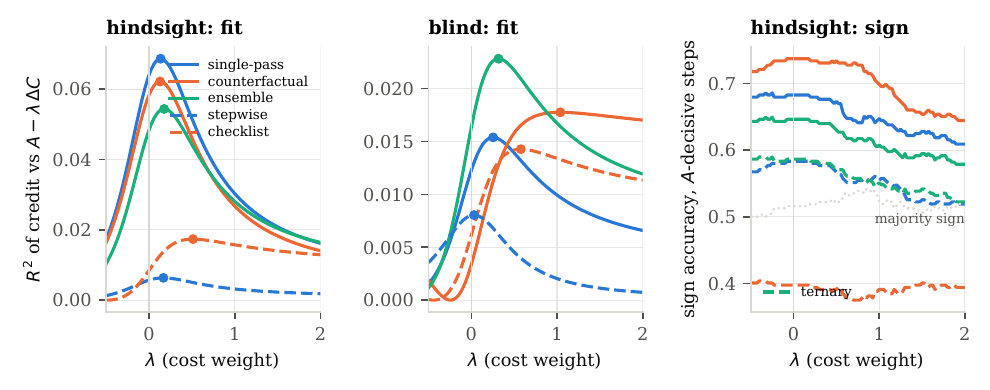}
\caption{Fitting the judges to a utility target $A-\lambda\,\Delta C$. Left and middle: $R^2$ of the affine fit of each graded judge's credit against the target as $\lambda$ varies, hindsight and blind; the dot is the closed-form maximiser from the joint regression of the credit on $A$ and $\Delta C$. Right: sign accuracy on the $A$-decisive steps against the sign of the target. $\Delta C$ is the relative cost advantage. GPT-6 luna.}
\label{fig:lambda}
\end{figure}

\FloatBarrier
\paragraph{Is a judge's credit a mix of outcome and cost?}
A judge might be predicting neither $A$ nor $\Delta C$ but a utility
$A-\lambda\,\Delta C$. Figure~\ref{fig:lambda} fits each graded judge's
credit to that target over $\lambda$, with $\Delta C$ the relative cost
advantage (the two are uncorrelated in the ground truth, $r=0.001$, and
$\Delta C$ has twice the spread of $A$). Every judge's credit does carry
a cost term of the expected sign: dearer steps get less credit, holding
$A$ fixed. Under hindsight the fit is best at $\lambda^*=0.13$ for the
single-pass and counterfactual judges (bootstrap 95\% interval
0.04--0.27) and 0.18 for the ensemble, where a step that doubles the
remaining spend costs as much credit as a 0.13 drop in success
probability; blind, with no outcome to read, the counterfactual judge's
$\lambda^*$ rises to 1.0 and its cost term explains about four times the variance
its outcome term does. The term is small in absolute terms: the
single-pass $R^2$ rises from 0.064 to 0.069, the ensemble's from 0.048
to 0.054, and the sign of the credit is best explained by $A$ alone. On
the $A$-decisive steps, sign accuracy against $\mathrm{sign}(A-\lambda\,\Delta C)$
is flat to $\lambda=0.5$ and falls beyond it for every judge.

\FloatBarrier
\paragraph{What the cost dimension buys.}
Three things. First, labels where the success target has none: the 918
substantial-cost steps are three times the decisive steps, and 110 of
them lie on the 46 trajectories whose value is 0 or 1 at every cut,
which is also why the screen of Section~\ref{sec:benchmark} keeps a
task the policy always solves when its cost varies. The cost advantage
also keeps rising through a run while the success advantage falls away
in the last fifth (Appendix~\ref{app:datasets}). Second, a small but
real correction to how judges are read: their credit carries a cost
term, so a judge scored against the utility $A-\lambda\,\Delta C$ at its
own $\lambda^*$ looks slightly better than against $A$, the single-pass
$R^2$ rising from 0.064 to 0.069 and the affine-fit MSE falling in
step; the figures and tables of Section~\ref{sec:results} are against
$A$ alone, and the difference is within their intervals. Third, a
negative result with a clear cause: no judge reads the cost target,
because whether a step made the rest of the run dearer is not visible
in the trajectory text the way a wrong answer is, and the judge asked
directly about waste is at chance. A credit assigner that could see
token counts, or that reasoned about what a step commits the run to,
would be the first to score here, and the labels are in place.

%% file: sections/results_tables_cost.tex
\begin{table}[t]
\centering
\small
\caption{Judges against the cost target: the 918 steps with a substantial cost advantage. Sign accuracy of the predicted cost direction (the waste judge's own score; every other judge's negated advantage), its coverage, accuracy on the covered steps, and precision and recall of flagged wasteful steps against the steps that made the run dearer (base rate 0.19). Majority-sign chance 0.54. GPT-6 luna.}
\label{tab:cost}
\begin{tabular}{llccccc}
\toprule
assigner & condition & sign acc & coverage & sign$|$cov. & precision & recall \\
\midrule
waste & hindsight & 0.49 & 0.78 & 0.56 & 0.27 & 0.30 \\
waste & blind & 0.46 & 0.75 & 0.56 & 0.29 & 0.31 \\
counterfactual & hindsight & 0.48 & 0.69 & 0.53 & 0.21 & 0.39 \\
counterfactual & blind & 0.59 & 0.77 & 0.59 & 0.26 & 0.41 \\
ensemble & hindsight & 0.49 & 0.85 & 0.48 & 0.22 & 0.06 \\
ensemble & blind & 0.49 & 0.85 & 0.49 & 0.19 & 0.03 \\
single\_pass & hindsight & 0.45 & 0.43 & 0.47 & 0.24 & 0.04 \\
single\_pass & blind & 0.47 & 0.39 & 0.48 & 0.24 & 0.01 \\
ternary & hindsight & 0.42 & 0.87 & 0.48 & 0.21 & 0.18 \\
ternary & blind & 0.42 & 0.86 & 0.49 & 0.18 & 0.12 \\
stepwise & hindsight & 0.48 & 0.42 & 0.53 & 0.21 & 0.10 \\
stepwise & blind & 0.51 & 0.41 & 0.53 & 0.12 & 0.03 \\
checklist & hindsight & 0.36 & 0.55 & 0.54 & 0.50 & 0.00 \\
checklist & blind & 0.35 & 0.56 & 0.53 & 0.00 & 0.00 \\
whowhen\_aao & hindsight & 0.11 & 0.18 & 0.60 & 0.27 & 0.08 \\
whowhen\_aao & blind & 0.11 & 0.17 & 0.66 & 0.26 & 0.04 \\
tarl & hindsight & 0.03 & 0.07 & 0.43 & 0.19 & 0.05 \\
tarl & blind & 0.02 & 0.04 & 0.46 & 0.21 & 0.03 \\
\bottomrule
\end{tabular}
\end{table}

%% file: sections/analysis.tex
\section{Analysis of the ground truth and of the judges}
\label{sec:analysis}

Table~\ref{tab:dataset-full} gives the dataset statistics in full.

\input{sections/appendix_dataset_table}

\FloatBarrier
\subsection{How many rollouts are enough?}
\label{sec:samplesize}

Every labelled cut has $N{=}16$ rollouts, and the ledger of those
rollouts lets us ask two questions of the ground truth: how much the
estimates would move with fewer rollouts, and how well the ground truth
agrees with itself. For the first we draw $n \in \{4, 8\}$ rollouts per
cut with replacement and compare the resulting labels with the full-$N$
ones; for the second we split the rollouts of every cut into two
disjoint halves of eight and compare the two labellings with each other.
Table~\ref{tab:samplesize-full} reports both per benchmark.

\input{sections/analysis_reliability_table}

Three things follow. First, $N{=}16$ is enough for the success target:
eight rollouts already recover the full-$N$ sign of a decisive step
97--98\% of the time and the value to within 0.08--0.12, and two
independent halves of eight agree on the sign of steps both find decisive
98\% of the time, so the dataset uses $N{=}16$ for labelled cuts and
$N{=}8$ for the $V_0$ screening of Section~\ref{sec:benchmark}. Second,
ranking \emph{all} steps of a trajectory by advantage is close to the
noise floor: the two halves agree on that ranking with a Spearman
correlation of only 0.27--0.48, because most advantages are near zero,
whereas they agree on the sign of steps both find decisive 98\% of the
time, over 1,900--4,200 such pairs per benchmark.
Section~\ref{sec:metrics} draws the consequences for the choice of
metric and for the prior audit that used rank correlation, and
Appendix~\ref{app:rankmetrics} repeats the split at the audit's own
budget. Third, decisive steps are sparse: 313 of the 2,589 labelled
steps carry a decisive success advantage, 181 of the 364 fully labelled
trajectories contain none, and 46 sit at $\Vk \in \{0, 1\}$ at every
cut. This is the selection effect of Section~\ref{sec:benchmark}
measured directly, and it is where the cost target earns its place: 918
steps carry a substantial cost advantage, 110 of them in the 46
saturated trajectories. On one LakeQA task the policy solves every time,
a single step raised the expected remaining cost of the run by 194\%
(Appendix~\ref{sec:cost}).

\FloatBarrier
\subsection{How different is the next action when the policy is resampled?}
\label{sec:resample}

Each labelled cut also tells us what the policy would have done instead.
We compared the first resampled step of every rollout with the recorded
step at that cut over all 3,569 labelled cuts of the dataset, first by
exact match of tool names and normalised arguments, then by a judged
equivalence: GPT-6 luna is shown the task, the last four steps of the
prefix and the distinct first actions at the cut, the recorded one among
them, and partitions them into actions that would leave the task in the
same state (same information obtained, same files or cells changed, same
answer committed), ignoring flags, formatting and wording
(Table~\ref{tab:resample}). By exact match the recorded action is
reproduced by only 3--25\% of the rollouts on average and by none of them
at 55--86\% of the cuts, and the 16 rollouts produce 9--12 distinct
actions per cut. Much of that is surface variation: judged equivalent,
the recorded action is matched by 35--43\% of the rollouts, is never
matched at 28--38\% of the cuts, and the rollouts take 5--7 distinct
actions per cut, with two random rollouts agreeing 36--45\% of the time.
The clusters are real in the sense that matters: within a cluster the
continuation rewards vary by only 25--37\% of their variance across the
actions of a cut. SpreadsheetBench moves most, from 3\% to 36\% on the
recorded action, because its actions are scripts that differ in text
and rarely in effect; the breakdown by tool shows the same, with shell
commands matched by 1--3\% of rollouts verbatim and 23--30\% judged,
searches with \texttt{glob} 1--8\% and 6--58\%, and final messages
on SpreadsheetBench 2\% and 87\%. Two consequences for the benchmark
survive the refinement. The on-policy advantage still compares the
recorded action against a broad distribution of alternatives, five to
seven in effect rather than one, so a judge asked to name ``the''
alternative action is modelling a mode that exists at a minority of
cuts. And the recorded action is, at about a third of cuts, one the
policy would not take again, which is the population where the
advantage of the recorded action is most informative and where exact
matching had overstated how often it occurs.

\input{sections/analysis_resample_table}

\FloatBarrier
\subsection{Where judges fail}
\label{sec:failures}

The results of Section~\ref{sec:results} separate two questions: does a
judge know \emph{which} steps matter, and does it know \emph{how much}.
The second has a short answer, since no single-trajectory judge on GPT-6 luna explains more than 6\%
of the advantage variance. The first is where the judges differ, and
the amount of credit a judge spends on steps whose measured advantage is
flat tells us how. Under hindsight the single-pass judge gives
non-decisive steps a mean absolute credit of 0.13 and decisive steps
0.19, and credits only 8\% of the flat steps confidently (an absolute
advantage above 0.3); the counterfactual judge gives 0.39 and 0.47, and
is confident on 49\% of flat steps. It is the more accurate of the two
on the decisive steps it covers, and it covers more of them, but it
buys that coverage by being confident nearly everywhere: its imagined
alternative is almost always worse or better than the recorded action by
a wide margin, whether or not the rollouts agree. A judge that is right
on decisive steps and loud on flat ones is a poor surrogate advantage
and a good culprit finder only after thresholding, which is what the
point-of-commitment metric does. The ensemble sits between the two
(0.24 and 0.26, confident on 24\% of flat steps), and the label-only
judges are a special case: a ternary label is $\pm 1$ by the derivation
rules, so the ternary judge is maximally confident on 89\% of all steps
and its magnitudes carry no information beyond the sign, while the
attribution judges mark one step and are silent elsewhere.

Blind, every judge keeps its spending pattern and loses its accuracy:
the counterfactual judge still credits 40\% of flat steps confidently
and is right on 54\% of the decisive ones it credits. The step-level signal that
survives the loss of the outcome is small and concentrated in the
single-pass and ensemble judges, on the point of commitment more than on
the sign of individual steps. What a judge with the outcome in view
mostly does, then, is propagate the outcome backwards to the steps that
look responsible for it; that is a reasonable attribution strategy and
it is why the attribution judges are accurate on the few steps they name,
but it is not an estimate of the counterfactual, and it is unavailable to
the applications that need credit before the run has ended.
The failure is not noise. Every judge was run a second time with fresh
samples at the model's default temperature (Table~\ref{tab:judgenoise}):
on the decisive steps both runs credit confidently, the two runs agree
on the sign 87--100\% of the time under hindsight, their advantages
correlate at $R^2$ 0.5--0.7 for the one-pass judges, and they rank the
same step first in 43--93\% of trajectories. A judge that agrees with
itself at 0.95 and with the ground truth at 0.77 is systematically
wrong, not unlucky, and averaging more samples of it would not help;
the ensemble's gain over its members is small for the same reason.

%% file: sections/appendix_dataset_table.tex
\begin{table}[htbp]
\centering
\small
\caption{The dataset in full. Replay-clean: the recording replays to completion with the same reward. Kept: passed the screen of Section~\ref{sec:benchmark} (uncertain outcome, or cost variation). 
Fully labelled: every step has a value and an advantage. Decisive: the advantage interval excludes zero; substantial: the relative cost advantage is decisive and at least 10\%. 
}
\label{tab:dataset-full}
\begin{tabular}{lrrrr}
\toprule
 & LakeQA-mini & DABStep & SpreadsheetBench & total \\
\midrule
tasks recorded & 135 & 450 & 400 & 985 \\
recorded success rate & 0.61 & 0.51 & 0.76 & \\
replay-clean & 119 & 431 & 363 & 913 \\
mean $V_0$ & 0.62 & 0.51 & 0.73 & \\
tasks with $V_0 \le 0.1$ or $\ge 0.9$ & 83 & 212 & 250 & 545 \\
kept by the screen (of which by cost only) & 108 (59) & 300 (62) & 167 (19) & 575 \\
\midrule
trajectories with any label & 132 & 450 & 398 & 980 \\
fully labelled trajectories & 101 & 108 & 155 & 364 \\
mean steps, fully labelled & 7.8 & 7.8 & 5.6 & \\
steps with an advantage & 722 & 1125 & 742 & 2589 \\
decisive steps ($+$ / $-$) & 64 (26 / 38) & 154 (64 / 90) & 95 (61 / 34) & 313 \\
substantial cost steps & 337 & 331 & 250 & 918 \\
trajectories with a point of commitment & 28 & 90 & 75 & 193 \\
\bottomrule
\end{tabular}
\end{table}

%% file: sections/analysis_reliability_table.tex
\begin{table}[t]
\centering
\small
\caption{Reliability of the ground truth ($N{=}16$). Subsample: $n$ rollouts per cut drawn with replacement, against the full-$N$ estimate, 100 draws. Split half: eight rollouts against eight disjoint ones on cuts with sixteen valid rollouts, 100 random splits, over trajectories with at least three such steps; sign agreement on steps decisive in both halves.}
\label{tab:samplesize-full}
\begin{tabular}{lccc}
\toprule
 & LakeQA-mini & DABStep & SpreadsheetBench \\
\midrule
labelled cuts / decisive steps & 705 / 64 & 1122 / 154 & 742 / 95 \\
subsample $n{=}4$: RMSE of $\Vk$ & 0.12 & 0.16 & 0.14 \\
subsample $n{=}4$: sign agreement, decisive & 0.93 & 0.93 & 0.89 \\
subsample $n{=}8$: RMSE of $\Vk$ & 0.08 & 0.12 & 0.10 \\
subsample $n{=}8$: sign agreement, decisive & 0.98 & 0.98 & 0.97 \\
split half: Spearman of step ranking & 0.27 & 0.31 & 0.48 \\
split half: sign agreement, both decisive & 0.98 & 0.98 & 0.98 \\
split half: pairs both decisive & 1875 & 4198 & 2073 \\
\bottomrule
\end{tabular}
\end{table}

%% file: sections/analysis_resample_table.tex
\begin{table}[t]
\centering
\caption{Resampling review on the full dataset: the recorded step against the first resampled step of the $N{=}16$ rollouts at every labelled cut, by exact match of tool names and normalised arguments and by judged equivalence (GPT-6 luna partitions the distinct first actions at a cut, with the recorded one, into actions that would leave the task in the same state). The last row is the share of the between-action variance of continuation rewards that remains within clusters, over cuts where that variance is nonzero.}
\label{tab:resample}
\small
\begin{tabular}{lccc}
\toprule
 & LakeQA-mini & DABStep & SpreadsheetBench \\
\midrule
labelled cuts & 854 & 1575 & 1140 \\
mean $P(\text{recorded action})$, exact match & 0.25 & 0.21 & 0.03 \\
\quad judged equivalence & 0.35 & 0.43 & 0.36 \\
cuts where it is never resampled, exact & 63\% & 55\% & 86\% \\
\quad judged equivalence & 38\% & 28\% & 28\% \\
same tool names (fraction of rollouts) & 0.57 & 0.56 & 0.57 \\
distinct actions per cut, exact & 9.5 & 8.6 & 11.9 \\
\quad judged equivalence & 6.6 & 5.4 & 5.5 \\
pairs of rollouts with the same action, exact & 0.26 & 0.23 & 0.03 \\
\quad judged equivalence & 0.36 & 0.45 & 0.37 \\
reward variance within clusters / total & 0.25 & 0.32 & 0.37 \\
\bottomrule
\end{tabular}
\end{table}

%% file: sections/appendix_datasets.tex
\section{Per-dataset results}
\label{app:datasets}

\begin{figure}[htbp]
\centering
\includegraphics[width=\linewidth]{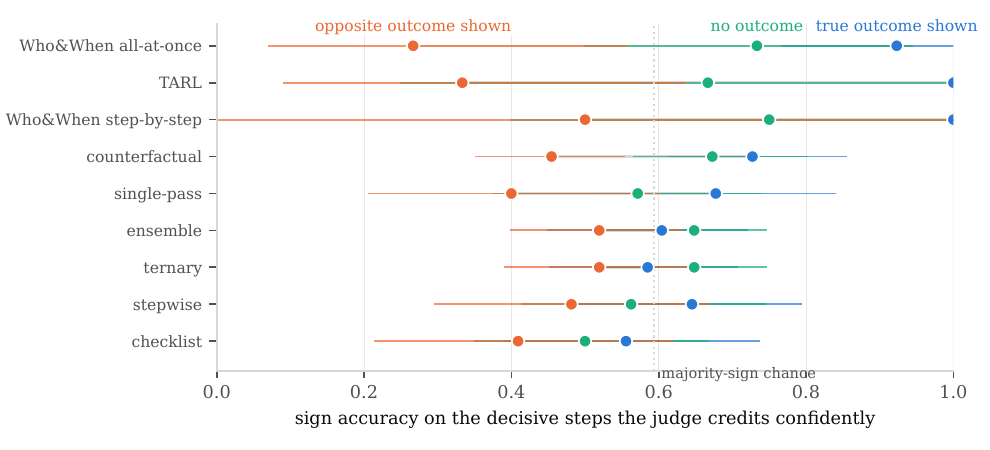}
\caption{LakeQA: sign accuracy on the decisive steps each judge credits confidently when shown the true outcome, no outcome, and the opposite outcome. Judges in the order of the pooled Figure~\ref{fig:conditions}; bars are 95\% bootstrap intervals over the 132 trajectories. GPT-6 luna.}
\label{fig:conditions-lakeqa}
\end{figure}

\begin{figure}[htbp]
\centering
\includegraphics[width=\linewidth]{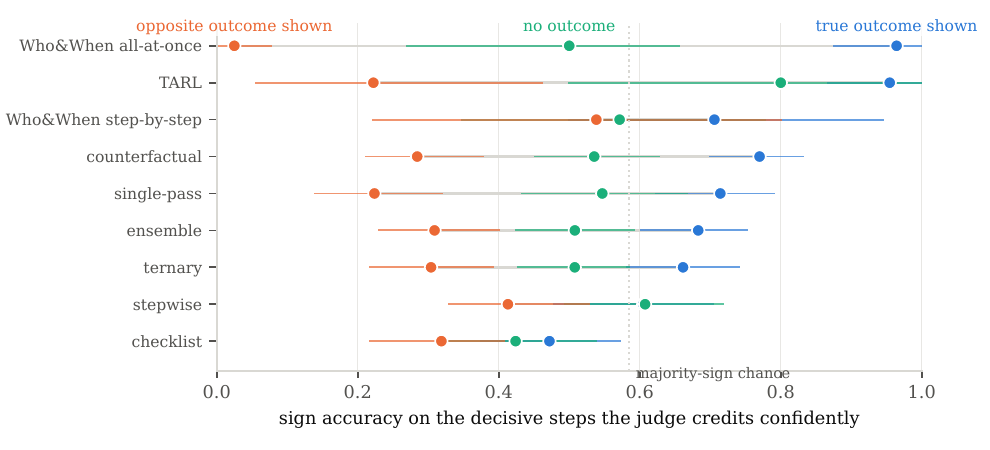}
\caption{DABStep: as Figure~\ref{fig:conditions-lakeqa}, over 450 trajectories.}
\label{fig:conditions-dabstep}
\end{figure}

\begin{figure}[htbp]
\centering
\includegraphics[width=\linewidth]{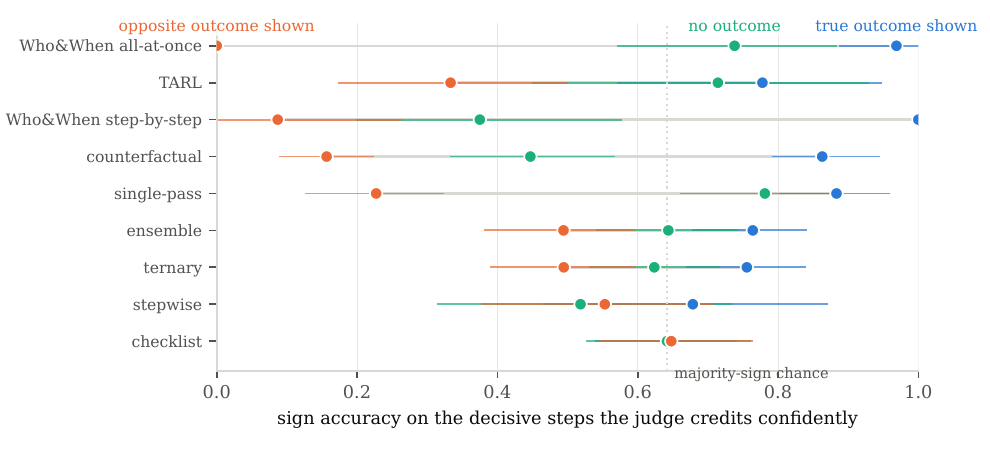}
\caption{SpreadsheetBench: as Figure~\ref{fig:conditions-lakeqa}, over 398 trajectories.}
\label{fig:conditions-ssb}
\end{figure}

The three benchmarks differ in what a trajectory shows. LakeQA's failures
are often visible in the text (a query that errors or returns nothing),
SpreadsheetBench's are not (a wrong cell looks like a right one), and
their decisive steps differ in composition: 59\% and 58\% of the
decisive steps on LakeQA and DABStep are harmful, 36\% on
SpreadsheetBench. Table~\ref{tab:datasets} and
Figures~\ref{fig:conditions-lakeqa}--\ref{fig:conditions-ssb} break the
results of Section~\ref{sec:results} down by dataset, with 95\%
bootstrap intervals over trajectories, which are wide: LakeQA has 64
decisive steps and 28 points of commitment.

\input{sections/appendix_datasets_table}

Two of the pooled findings are uneven across datasets. First, the
hindsight judges' sign accuracy is clearly above the majority-sign
chance only on SpreadsheetBench (0.81--0.83 for the single-pass and
counterfactual judges against 0.64); on DABStep the margin is 0.08--0.13,
and on LakeQA the single-pass judge is below chance and the
counterfactual judge's interval includes it. Second, the outcome leak
of Section~\ref{sec:results} is strongest where the outcome is invisible
in the trajectory. On SpreadsheetBench the counterfactual judge falls
from 0.83 to 0.44 blind and inverts to 0.18 when shown the opposite
outcome; on LakeQA it scores 0.67 blind against 0.66 with the outcome,
its harm-detection area is 0.80 blind against 0.79, and the flipped
outcome costs it accuracy without inverting it. On LakeQA a good part
of the signal is in the steps themselves.

The point of commitment is hardest to locate on DABStep, where every
judge is between 0.12 and 0.33 in the top one against a chance of 0.13,
whereas the single-pass judge and the ensemble reach 0.51 and 0.52 on
SpreadsheetBench. The checklist judge's harm-detection area
falls to the base rate on SpreadsheetBench (0.37 against 0.36), and the
stepwise judge's is its lowest there (0.60), while both are well above
the base rate on the other two.

\begin{figure}[htbp]
\centering
\includegraphics[width=\linewidth]{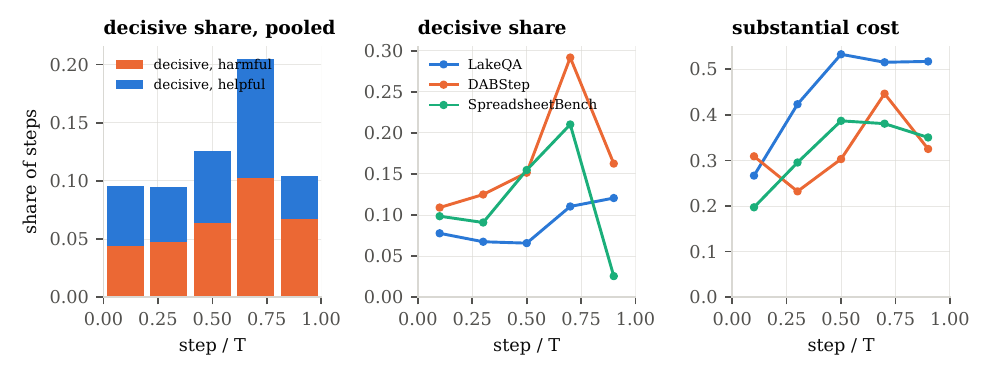}
\caption{Ground truth by relative position, step over run length, on the 364 fully labelled trajectories (2,126 steps). Left: share of steps whose success advantage is decisive, split by sign, pooled. Middle: the same share per dataset. Right: share of steps with a substantial cost advantage per dataset.}
\label{fig:position}
\end{figure}

\paragraph{Where in a run the credit lies.}
Figure~\ref{fig:position} bins the ground truth of the 364 fully
labelled trajectories by relative position, the step index over the
run's length. Decisive steps concentrate in the fourth fifth of a run,
21\% of the steps there against 9--10\% in the first two fifths, and
fall back to 10\% in the last fifth, where the value has usually
saturated and the remaining steps finish what was already decided. The
fall is sharpest on SpreadsheetBench, from 21\% to 3\%, and absent on
LakeQA, whose decisive share rises to the end. Harmful and helpful
decisive steps are balanced at every position except the last fifth,
where harmful ones dominate (7\% against 4\%). The share of steps with
a substantial cost advantage rises through the run, from 27\% to
40--45\%, and does not fall at the end, so the cost target keeps
carrying signal where the success target has gone quiet. The size of a
decisive advantage does not depend on position: its mean magnitude is
0.41--0.49 in every bin.

%% file: sections/appendix_datasets_table.tex
\begin{table}[t]
\centering\footnotesize
\setlength{\tabcolsep}{3.5pt}
\begin{tabular}{llcccccc}
\toprule
 & & \multicolumn{3}{c}{hindsight} & \multicolumn{3}{c}{blind} \\
\cmidrule(lr){3-5}\cmidrule(lr){6-8}
dataset & judge & sign & PoC@1 & harm & sign & PoC@1 & harm \\
\midrule
LakeQA & \emph{chance} & 0.59 & 0.13 & 0.59 & 0.59 & 0.13 & 0.59 \\
 & single-pass & 0.55 & 0.25 & 0.83 & 0.53 & 0.21 & 0.71 \\
 & counterfactual & 0.66 & 0.29 & 0.79 & 0.67 & 0.36 & 0.80 \\
 & ensemble & 0.58 & 0.39 & 0.81 & 0.61 & 0.25 & 0.78 \\
 & ternary & 0.48 & 0.14 & -- & 0.55 & 0.29 & -- \\
\addlinespace
DABStep & \emph{chance} & 0.58 & 0.13 & 0.58 & 0.58 & 0.13 & 0.58 \\
 & single-pass & 0.66 & 0.33 & 0.82 & 0.47 & 0.21 & 0.64 \\
 & counterfactual & 0.71 & 0.16 & 0.77 & 0.52 & 0.14 & 0.60 \\
 & ensemble & 0.62 & 0.24 & 0.81 & 0.53 & 0.28 & 0.67 \\
 & ternary & 0.55 & 0.27 & -- & 0.42 & 0.21 & -- \\
\addlinespace
SpreadsheetBench & \emph{chance} & 0.64 & 0.18 & 0.36 & 0.64 & 0.18 & 0.36 \\
 & single-pass & 0.81 & 0.51 & 0.79 & 0.68 & 0.41 & 0.58 \\
 & counterfactual & 0.83 & 0.25 & 0.80 & 0.44 & 0.21 & 0.42 \\
 & ensemble & 0.73 & 0.52 & 0.76 & 0.61 & 0.39 & 0.55 \\
 & ternary & 0.72 & 0.25 & -- & 0.61 & 0.17 & -- \\
\bottomrule
\end{tabular}
\caption{Key metrics per dataset, GPT-6 luna. Sign accuracy on decisive steps, point of commitment in the top one, and the harm-detection area over decisive steps, against the chance level of each (majority sign, random pick, flagging everything). The ternary judge is label-only and has no area.}
\label{tab:datasets}
\end{table}

%% file: main.bbl
\begin{thebibliography}{40}
\providecommand{\natexlab}[1]{#1}
\providecommand{\url}[1]{\texttt{#1}}
\expandafter\ifx\csname urlstyle\endcsname\relax
  \providecommand{\doi}[1]{doi: #1}\else
  \providecommand{\doi}{doi: \begingroup \urlstyle{rm}\Url}\fi

\bibitem[Arjona-Medina et~al.(2019)Arjona-Medina, Gillhofer, Widrich,
  Unterthiner, Brandstetter, and Hochreiter]{arjona2019rudder}
Jose~A. Arjona-Medina, Michael Gillhofer, Michael Widrich, Thomas Unterthiner,
  Johannes Brandstetter, and Sepp Hochreiter.
\newblock {RUDDER}: Return decomposition for delayed rewards.
\newblock In \emph{Advances in Neural Information Processing Systems},
  volume~32, pages 13566--13577, 2019.
\newblock URL
  \url{https://proceedings.neurips.cc/paper/2019/hash/16105fb9cc614fc29e1bda00dab60d41-Abstract.html}.

\bibitem[Chae et~al.(2025)Chae, Kim, Cho, Kim, Moon, Hwangbo, Lim, Kim, Hwang,
  Gwak, Choi, Kang, Im, Cho, Kim, Han, Kwon, Kim, woo Kwak, Kang, and
  Yeo]{webshepherd2025}
Hyungjoo Chae, Sunghwan Kim, Junhee Cho, Seungone Kim, Seungjun Moon, Gyeom
  Hwangbo, Dongha Lim, Minjin Kim, Yeonjun Hwang, Minju Gwak, Dongwook Choi,
  Minseok Kang, Gwanhoon Im, ByeongUng Cho, Hyojun Kim, Jun~Hee Han, Taeyoon
  Kwon, Minju Kim, Beong woo Kwak, Dongjin Kang, and Jinyoung Yeo.
\newblock {Web-Shepherd:} advancing {PRMs} for reinforcing web agents.
\newblock \emph{arXiv preprint arXiv:2505.15277}, 2025.
\newblock URL \url{https://arxiv.org/abs/2505.15277}.

\bibitem[Chen et~al.(2026)Chen, Sun, Wang, Wang, Zhang, Shen, Li, and
  Zhang]{c32026}
Yanjun Chen, Yirong Sun, Hanlin Wang, Jinghan Wang, Xinming Zhang, Xiaoyu Shen,
  Wenjie Li, and Wei Zhang.
\newblock The trace is the state: Exact credit assignment for {LLM} agent
  teams.
\newblock \emph{arXiv preprint arXiv:2603.06859}, 2026.
\newblock URL \url{https://arxiv.org/abs/2603.06859}.

\bibitem[Choudhury(2025)]{choudhury2025agentprm}
Sanjiban Choudhury.
\newblock Process reward models for {LLM} agents: Practical framework and
  directions.
\newblock \emph{arXiv preprint arXiv:2502.10325}, 2025.
\newblock URL \url{https://arxiv.org/abs/2502.10325}.

\bibitem[Egg et~al.(2025)Egg, Goyanes, Kingma, Mora, von Werra, and
  Wolf]{egg2025dabstep}
Alex Egg, Martin~Iglesias Goyanes, Friso Kingma, Andreu Mora, Leandro von
  Werra, and Thomas Wolf.
\newblock {DABstep}: Data agent benchmark for multi-step reasoning.
\newblock \emph{arXiv preprint arXiv:2506.23719}, 2025.
\newblock URL \url{https://arxiv.org/abs/2506.23719}.

\bibitem[Fan et~al.(2026)Fan, Ye, Huo, Chen, Guo, Yang, Yang, Ye, Chen, Chen,
  Cong, and Lin]{agentprocessbench2026}
Shengda Fan, Xuyan Ye, Yupeng Huo, Zhi-Yuan Chen, Yiju Guo, Shenzhi Yang,
  Wenkai Yang, Shuqi Ye, Jingwen Chen, Haotian Chen, Xin Cong, and Yankai Lin.
\newblock {AgentProcessBench:} diagnosing {Step-Level} process quality in
  {Tool-Using} agents.
\newblock \emph{arXiv preprint arXiv:2603.14465}, 2026.
\newblock URL \url{https://arxiv.org/abs/2603.14465}.

\bibitem[Feng et~al.(2025)Feng, Xue, Liu, and An]{gigpo2025}
Lang Feng, Zhenghai Xue, Tingcong Liu, and Bo~An.
\newblock {Group-in-Group} policy optimization for {LLM} agent training.
\newblock In \emph{Advances in Neural Information Processing Systems
  (NeurIPS)}, 2025.
\newblock URL \url{https://arxiv.org/abs/2505.10978}.

\bibitem[Gandhi et~al.(2026)Gandhi, Goyal, Kate, and Rizk]{draco2026}
Shubham Gandhi, Saurabh Goyal, Kiran Kate, and Yara Rizk.
\newblock {DRACO:} {Fine-Grained} credit assignment with dynamic rubrics for
  {Long-Horizon} agent training.
\newblock \emph{arXiv preprint arXiv:2609.04094}, 2026.
\newblock URL \url{https://arxiv.org/abs/2609.04094}.

\bibitem[Greensmith et~al.(2004)Greensmith, Bartlett, and
  Baxter]{greensmith2004variance}
Evan Greensmith, Peter~L. Bartlett, and Jonathan Baxter.
\newblock Variance reduction techniques for gradient estimates in reinforcement
  learning.
\newblock \emph{Journal of Machine Learning Research}, 5:\penalty0 1471--1530,
  2004.
\newblock URL \url{https://jmlr.org/papers/v5/greensmith04a.html}.

\bibitem[{Harbor Framework Team}(2026)]{harbor2026}
{Harbor Framework Team}.
\newblock {Harbor: A framework for evaluating and optimizing agents and models
  in container environments}, September 2026.
\newblock URL \url{https://github.com/harbor-framework/harbor}.

\bibitem[Hernández-Gutiérrez et~al.(2026)Hernández-Gutiérrez, Merler,
  Auzina, Strüber, Prabhu, and Bethge]{qval2026}
Sergio Hernández-Gutiérrez, Matteo Merler, Ilze~Amanda Auzina, Joschka
  Strüber, Ameya Prabhu, and Matthias Bethge.
\newblock {QVal}: Evaluating dense supervision signals for {Long-Horizon} {LLM}
  agents.
\newblock \emph{arXiv preprint arXiv:2606.32034}, 2026.
\newblock URL \url{https://arxiv.org/abs/2606.32034}.
\newblock Project page \url{https://q-val.com}.

\bibitem[Jung et~al.(2026)Jung, Ramesh, Wang, Li, Hao, Hu, Chen,
  Chandrasekaran, Banburski-Fahey, and Lanier]{prover2026}
Dongwon Jung, Hemanth~Neelgund Ramesh, Yifan Wang, Xiaomin Li, Yuexing Hao,
  Yu~Hu, Muhao Chen, Varun Chandrasekaran, Andrzej Banburski-Fahey, and Jaron
  Lanier.
\newblock Targeting pivotal decisions for credit assignment in agentic
  reinforcement learning.
\newblock \emph{arXiv preprint arXiv:2609.36178}, 2026.
\newblock URL \url{https://arxiv.org/abs/2609.36178}.

\bibitem[Kazemnejad et~al.(2024)Kazemnejad, Aghajohari, Portelance, Sordoni,
  Reddy, Courville, and Roux]{vineppo2024}
Amirhossein Kazemnejad, Milad Aghajohari, Eva Portelance, Alessandro Sordoni,
  Siva Reddy, Aaron Courville, and Nicolas~Le Roux.
\newblock {VinePPO:} refining credit assignment in {RL} training of {LLMs}.
\newblock \emph{arXiv preprint arXiv:2410.01679}, 2024.
\newblock URL \url{https://arxiv.org/abs/2410.01679}.

\bibitem[Li et~al.(2026{\natexlab{a}})Li, Yao, Tan, Liu, and
  Guo]{toolprmbench2026}
Dawei Li, Yuguang Yao, Zhen Tan, Huan Liu, and Ruocheng Guo.
\newblock {ToolPRMBench:} evaluating and advancing process reward models for
  tool-using agents.
\newblock In \emph{Proceedings of ACL}, 2026{\natexlab{a}}.
\newblock URL \url{https://arxiv.org/abs/2601.12294}.

\bibitem[Li et~al.(2026{\natexlab{b}})Li, Wang, Yan, Tian, Xu, Song, Xu, and
  Cheong]{salt2026}
Jiazheng Li, Yawei Wang, David Yan, Yijun Tian, Zhichao Xu, Huan Song, Panpan
  Xu, and Lin~Lee Cheong.
\newblock {SALT:} step-level advantage assignment for long-horizon agents via
  trajectory graph.
\newblock In \emph{Findings of EACL}, 2026{\natexlab{b}}.
\newblock URL \url{https://arxiv.org/abs/2510.20022}.

\bibitem[Li et~al.(2026{\natexlab{c}})Li, Tian, Chen, Zhang, Liu, Ban, and
  Zhuang]{ccpo2026}
Zhongyi Li, Wan Tian, Jinju Chen, Huiming Zhang, Yang Liu, Yikun Ban, and
  Fuzhen Zhuang.
\newblock Counterfactual credit policy optimization for {Multi-Agent}
  collaboration.
\newblock \emph{arXiv preprint arXiv:2603.21563}, 2026{\natexlab{c}}.
\newblock URL \url{https://arxiv.org/abs/2603.21563}.

\bibitem[Ma et~al.(2024)Ma, Zhang, Zhang, Yu, Zhang, Zhang, Luo, Wang, and
  Tang]{ma2024spreadsheetbench}
Zeyao Ma, Bohan Zhang, Jing Zhang, Jifan Yu, Xiaokang Zhang, Xiaohan Zhang,
  Sijia Luo, Xi~Wang, and Jie Tang.
\newblock {SpreadsheetBench}: Towards challenging real world spreadsheet
  manipulation.
\newblock \emph{Advances in Neural Information Processing Systems},
  37:\penalty0 94871--94908, 2024.
\newblock URL
  \url{https://proceedings.neurips.cc/paper_files/paper/2024/hash/ac840df270ac537dd74530a15c332684-Abstract-Datasets_and_Benchmarks_Track.html}.

\bibitem[Meng et~al.(2026)Meng, Sun, Zhang, and Hou]{cvtrl2026}
Renwei Meng, Chengyi Sun, Hongyi Zhang, and Xiaoyi Hou.
\newblock Learning which {Evidence-Seeking} decisions matter: Calibrated
  counterfactual replay for language agents.
\newblock \emph{arXiv preprint arXiv:2606.05263}, 2026.
\newblock URL \url{https://arxiv.org/abs/2606.05263}.

\bibitem[Minsky(1961)]{minsky1961steps}
Marvin Minsky.
\newblock Steps toward artificial intelligence.
\newblock \emph{Proceedings of the IRE}, 49\penalty0 (1):\penalty0 8--30, 1961.
\newblock \doi{10.1109/JRPROC.1961.287775}.
\newblock URL \url{https://courses.csail.mit.edu/6.803/pdf/steps.pdf}.

\bibitem[Ni et~al.(2023)Ni, Ma, Eysenbach, and Bacon]{ni2023transformers}
Tianwei Ni, Michel Ma, Benjamin Eysenbach, and Pierre-Luc Bacon.
\newblock When do transformers shine in {RL}? {Decoupling} memory from credit
  assignment.
\newblock In \emph{Advances in Neural Information Processing Systems},
  volume~36, 2023.
\newblock URL
  \url{https://proceedings.neurips.cc/paper_files/paper/2023/hash/9dc5accb1e4f4a9798eae145f2e4869b-Abstract-Conference.html}.

\bibitem[Oh et~al.(2026)Oh, Li, Park, Yeh, Mallick, and Li]{progressadv2026}
Changdae Oh, Wendi Li, Seongheon Park, Samuel Yeh, Tanwi Mallick, and Sharon
  Li.
\newblock Neglected free lunch from post-training: Progress advantage for {LLM}
  agents.
\newblock \emph{arXiv preprint arXiv:2606.26080}, 2026.
\newblock URL \url{https://arxiv.org/abs/2606.26080}.

\bibitem[Pignatelli et~al.(2024)Pignatelli, Ferret, Geist, Mesnard, van
  Hasselt, Pietquin, and Toni]{pignatelli2024survey}
Eduardo Pignatelli, Johan Ferret, Matthieu Geist, Thomas Mesnard, Hado van
  Hasselt, Olivier Pietquin, and Laura Toni.
\newblock A survey of temporal credit assignment in deep reinforcement
  learning.
\newblock \emph{Transactions on Machine Learning Research}, 2024.
\newblock URL \url{https://arxiv.org/abs/2312.01072}.

\bibitem[Shah(2026)]{car2026}
Jaineet Shah.
\newblock Causal agent replay: Counterfactual attribution for {LLM-Agent}
  failures.
\newblock \emph{arXiv preprint arXiv:2606.08275}, 2026.
\newblock URL \url{https://arxiv.org/abs/2606.08275}.

\bibitem[Shao et~al.(2024)Shao, Wang, Zhu, Xu, Song, Bi, Zhang, Zhang, Li, Wu,
  and Guo]{shao2024deepseekmath}
Zhihong Shao, Peiyi Wang, Qihao Zhu, Runxin Xu, Junxiao Song, Xiao Bi, Haowei
  Zhang, Mingchuan Zhang, Y.~K. Li, Y.~Wu, and Daya Guo.
\newblock {DeepSeekMath}: Pushing the limits of mathematical reasoning in open
  language models.
\newblock \emph{arXiv preprint arXiv:2402.03300}, 2024.
\newblock URL \url{https://arxiv.org/abs/2402.03300}.

\bibitem[Song et~al.(2025)Song, Su, Qu, Zhou, and Cheng]{prmbench2025}
Mingyang Song, Zhaochen Su, Xiaoye Qu, Jiawei Zhou, and Yu~Cheng.
\newblock {PRMBench:} a fine-grained and challenging benchmark for
  {Process-Level} reward models.
\newblock \emph{arXiv preprint arXiv:2501.03124}, 2025.
\newblock URL \url{https://arxiv.org/abs/2501.03124}.

\bibitem[Sutton(1984)]{sutton1984temporal}
Richard~S. Sutton.
\newblock \emph{Temporal credit assignment in reinforcement learning}.
\newblock PhD thesis, University of Massachusetts Amherst, 1984.
\newblock URL \url{https://www.proquest.com/docview/303321395}.

\bibitem[Tan et~al.(2026)Tan, Yang, Chen, Shao, Wen, Shen, Luo, Du, Guo, and
  Li]{hcapo2026}
Hui-Ze Tan, Xiao-Wen Yang, Hao Chen, Jie-Jing Shao, Yi~Wen, Yuteng Shen,
  Weihong Luo, Xiku Du, Lan-Zhe Guo, and Yu-Feng Li.
\newblock Hindsight credit assignment for {Long-Horizon} {LLM} agents.
\newblock \emph{arXiv preprint arXiv:2603.08754}, 2026.
\newblock URL \url{https://arxiv.org/abs/2603.08754}.

\bibitem[Tan et~al.(2025)Tan, Qu, Tu, Ge, Liu, Koehn, and Lu]{tarl2025}
Weiting Tan, Xinghua Qu, Ming Tu, Meng Ge, Andy~T. Liu, Philipp Koehn, and
  Lu~Lu.
\newblock {Process-Supervised} reinforcement learning for interactive
  multimodal {Tool-Use} agents.
\newblock \emph{arXiv preprint arXiv:2509.14480}, 2025.
\newblock URL \url{https://arxiv.org/abs/2509.14480}.

\bibitem[Wang et~al.(2026{\natexlab{a}})Wang, Liu, Liu, Wijaya, Zhou, Wu, Chen,
  You, Vir, Pinto, Fan, Zhang, Freire, and Wu]{wang2026lakeqa}
Haonan Wang, Jiaxiang Liu, Yurong Liu, Austin~Senna Wijaya, Tianle Zhou, Eden
  Wu, Yijia Chen, Wanting You, Reya Vir, Daniela Pinto, Grace Fan, Yusen Zhang,
  Juliana Freire, and Eugene Wu.
\newblock {LakeQA}: An exploratory {QA} benchmark over a million-scale data
  lake.
\newblock In \emph{Proceedings of the 43rd International Conference on Machine
  Learning (ICML)}, 2026{\natexlab{a}}.
\newblock URL \url{https://arxiv.org/abs/2606.10460}.
\newblock \url{https://openreview.net/forum?id=gWoEOFW0CR}.

\bibitem[Wang et~al.(2026{\natexlab{b}})Wang, Zheng, and Xu]{rtmc2026}
Tao Wang, Suhang Zheng, and Xiaoxiao Xu.
\newblock {RTMC:} {Step-Level} credit assignment via rollout trees.
\newblock \emph{arXiv preprint arXiv:2604.11037}, 2026{\natexlab{b}}.
\newblock URL \url{https://arxiv.org/abs/2604.11037}.

\bibitem[Wei et~al.(2025)Wei, Zeng, Li, Wang, Brown, Frunza, Deng, Schneider,
  Nevmyvaka, Zhao, Garcia, and Hong]{turnlevel2025}
Quan Wei, Siliang Zeng, Chenliang Li, Zhongruo Wang, William Brown, Oana
  Frunza, Wei Deng, Anderson Schneider, Yuriy Nevmyvaka, Yang~Katie Zhao,
  Alfredo Garcia, and Mingyi Hong.
\newblock Reinforcing {Multi-Turn} reasoning in {LLM} agents via {Fine-Grained}
  reward structure and credit assignment.
\newblock \emph{arXiv preprint arXiv:2505.11821}, 2025.
\newblock URL \url{https://arxiv.org/abs/2505.11821}.

\bibitem[Xi et~al.(2025)Xi, Liao, Li, Yang, Chen, Zhang, Wang, Jin, Zhou, Guan,
  Wu, Ji, Gui, Zhang, and Huang]{agentprm2025promise}
Zhiheng Xi, Chenyang Liao, Guanyu Li, Yajie Yang, Wenxiang Chen, Zhihao Zhang,
  Binghai Wang, Senjie Jin, Yuhao Zhou, Jian Guan, Wei Wu, Tao Ji, Tao Gui,
  Qi~Zhang, and Xuanjing Huang.
\newblock {AgentPRM:} process reward models for {LLM} agents via {Step-Wise}
  promise and progress.
\newblock \emph{arXiv preprint arXiv:2511.08325}, 2025.
\newblock URL \url{https://arxiv.org/abs/2511.08325}.

\bibitem[Xie et~al.(2025)Xie, Shi, Tian, Yao, and Zhang]{capo2025}
Guofu Xie, Yunsheng Shi, Hongtao Tian, Ting Yao, and Xiao Zhang.
\newblock {CAPO:} towards enhancing {LLM} reasoning through generative credit
  assignment.
\newblock \emph{arXiv preprint arXiv:2508.02298}, 2025.
\newblock URL \url{https://arxiv.org/abs/2508.02298}.

\bibitem[Zhang(2026{\natexlab{a}})]{casurvey2026}
Chenchen Zhang.
\newblock From reasoning to agentic: Credit assignment in reinforcement
  learning for large language models.
\newblock \emph{arXiv preprint arXiv:2604.09459}, 2026{\natexlab{a}}.
\newblock URL \url{https://arxiv.org/abs/2604.09459}.

\bibitem[Zhang et~al.(2026)Zhang, Wang, Chen, Zhou, Wang, and
  Yan]{zhang2026agentracer}
Guibin Zhang, Junhao Wang, Junjie Chen, Wangchunshu Zhou, Kun Wang, and
  Shuicheng Yan.
\newblock {AgenTracer:} who is inducing failure in the {LLM} agentic systems?
\newblock In \emph{International Conference on Learning Representations
  (ICLR)}, 2026.
\newblock URL \url{https://arxiv.org/abs/2509.03312}.

\bibitem[Zhang(2026{\natexlab{b}})]{zhang2026credit}
Haiyue Zhang.
\newblock Credit without ground truth: {Claim-Matched} evaluation of
  {Step-Level} credit with finite executed replay.
\newblock \emph{arXiv preprint arXiv:2608.19760}, 2026{\natexlab{b}}.
\newblock URL \url{https://arxiv.org/abs/2608.19760}.

\bibitem[Zhang et~al.(2025{\natexlab{a}})Zhang, Yin, Zhang, Liu, Han, Zhang,
  Li, Wang, Wang, Chen, and Wu]{zhang2025whowhen}
Shaokun Zhang, Ming Yin, Jieyu Zhang, Jiale Liu, Zhiguang Han, Jingyang Zhang,
  Beibin Li, Chi Wang, Huazheng Wang, Yiran Chen, and Qingyun Wu.
\newblock Which agent causes task failures and when? on automated failure
  attribution of {LLM} {Multi-Agent} systems.
\newblock In \emph{Proceedings of the 42nd International Conference on Machine
  Learning (ICML)}, 2025{\natexlab{a}}.
\newblock URL \url{https://arxiv.org/abs/2505.00212}.

\bibitem[Zhang et~al.(2025{\natexlab{b}})Zhang, Huang, Song, Zhu, Zhang, Zhao,
  and Zhao]{criticsearch2025}
Yaocheng Zhang, Haohuan Huang, Zijun Song, Yuanheng Zhu, Qichao Zhang, Zijie
  Zhao, and Dongbin Zhao.
\newblock {CriticSearch}: Fine-grained credit assignment for search agents via
  a retrospective critic.
\newblock \emph{arXiv preprint arXiv:2511.12159}, 2025{\natexlab{b}}.
\newblock URL \url{https://arxiv.org/abs/2511.12159}.

\bibitem[Zheng et~al.(2024)Zheng, Zhang, Zhang, Lin, Lu, Yu, Liu, Zhou, and
  Lin]{processbench2024}
Chujie Zheng, Zhenru Zhang, Beichen Zhang, Runji Lin, Keming Lu, Bowen Yu,
  Dayiheng Liu, Jingren Zhou, and Junyang Lin.
\newblock {ProcessBench:} identifying process errors in mathematical reasoning.
\newblock \emph{arXiv preprint arXiv:2412.06559}, 2024.
\newblock URL \url{https://arxiv.org/abs/2412.06559}.

\bibitem[Zhou et~al.(2025)Zhou, Jiang, Tian, Weston, Levine, Sukhbaatar, and
  Li]{sweetrl2025}
Yifei Zhou, Song Jiang, Yuandong Tian, Jason Weston, Sergey Levine, Sainbayar
  Sukhbaatar, and Xian Li.
\newblock {SWEET-RL:} training {Multi-Turn} {LLM} agents on collaborative
  reasoning tasks.
\newblock \emph{arXiv preprint arXiv:2503.15478}, 2025.
\newblock URL \url{https://arxiv.org/abs/2503.15478}.

\end{thebibliography}
